\documentclass[lettersize,journal]{IEEEtran}
\usepackage{amsmath,amsfonts}
\usepackage{algorithmic}
\usepackage{algorithm}
\usepackage{array}
\usepackage[caption=false,font=normalsize,labelfont=sf,textfont=sf]{subfig}
\usepackage{textcomp}
\usepackage{stfloats}
\usepackage{url}
\usepackage{verbatim}
\usepackage{graphicx}
\usepackage{cite}
\usepackage{booktabs}
\usepackage{multirow}

\usepackage{xcolor}

\begin{document}

\title{Cross-Modal Mixture for Knowledge Transfer in Spiking Neural Networks}

\author{IEEE Publication Technology,~\IEEEmembership{Staff,~IEEE,}
\thanks{This paper was produced by the IEEE Publication Technology Group. They are in Piscataway, NJ.}
\thanks{Manuscript received April 19, 2021; revised August 16, 2021.}}

\markboth{Journal of \LaTeX\ Class Files,~Vol.~14, No.~8, August~2021}%
{Shell \MakeLowercase{\textit{et al.}}: A Sample Article Using IEEEtran.cls for IEEE Journals}


\author{Sikai~Jin\IEEEauthorrefmark{2},
Yuqi~Xie\IEEEauthorrefmark{2},
Shuhan~Ye,
Chong~Wang\IEEEauthorrefmark{1},
Haoyi~Yuan,
and Jiangbo~Qian%
\thanks{Manuscript received 6 October 2026. This work was supported by the
Zhejiang Provincial Natural Science Foundation (LMS26F030012, ZCLQN25F0207),
National Natural Science Foundation of China (No. 62271274),
Ningbo S\&T Project (No. 2024Z004), and Ningbo Major Research and
Development Plan Project (No. 2023Z225).}%
\thanks{\IEEEauthorrefmark{2}Sikai Jin and Yuqi Xie contributed equally
to this work and share first authorship.}%
\thanks{\IEEEauthorrefmark{1}Corresponding author: Chong Wang.}%
\thanks{Sikai Jin, Yuqi Xie, Chong Wang, and Jiangbo Qian are with
Ningbo University, Ningbo, China. E-mail: 236003337@nbu.edu.cn,
2411100305@nbu.edu.cn, wangchong@nbu.edu.cn, qianjiangbo@nbu.edu.cn.}%
\thanks{Shuhan Ye is with Nanyang Technological University, Singapore.
E-mail: shuhan006@e.ntu.edu.sg.}%
\thanks{Haoyi Yuan is with PQC Lab, Hangzhou PQCTech Co., Ltd.,
Hangzhou, China. E-mail: haoyiyuan001@gmail.com.}%
\thanks{Chong Wang and Jiangbo Qian are also with Merchants' Guild
Economics and Cultural Intelligent Computing Laboratory.}%
}

\markboth{IEEE Transactions on Image Processing}%
{Jin \MakeLowercase{\textit{et al.}}: Cross-Modal Mixture for Knowledge Transfer in Spiking Neural Networks}

\maketitle

\begin{abstract}
Spiking neural networks (SNNs) are promising for event-based vision due to their event-driven nature and inherent ability to model spatio-temporal dynamics. A practical way to improve event-based SNN recognition is to transfer complementary knowledge from static RGB data to the event domain. However, existing RGB-to-event transfer methods mainly rely on coarse global alignment and thus do not fully exploit fine-grained spatial interaction between RGB and DVS features. Moreover, although some methods improve transfer through training strategies or auxiliary optimization objectives, they usually treat multi-timestep outputs uniformly. To address these issues, we propose a \emph{Cross-Modal Mixture} (CM$^2$) framework for effective knowledge transfer in event-based recognition tasks. Unlike conventional multimodal fusion, CM$^2$ performs RGB-to-event knowledge transfer during training and enables DVS-only inference. Specifically, we introduce a \emph{Cross-modal Feature Mixture} (CFM) module for region-wise feature recombination between RGB and DVS representations. We further develop a \emph{Cross-modal Logit Mixture} (CLM) module, which uses reliable timestep-wise predictions as supervision to improve temporal consistency. Together, CFM and CLM enhance spatial complementarity and temporal robustness. Extensive experiments on multiple RGB-to-event benchmarks demonstrate the effectiveness of our method. The code will be released upon acceptance.
\end{abstract}

\begin{IEEEkeywords}
Event-based vision, spiking neural networks, cross-modal knowledge transfer.
\end{IEEEkeywords}

\section{Introduction}
Spiking neural networks (SNNs), as a class of brain-inspired neural models, have attracted increasing attention due to their event-driven computation paradigm and inherent temporal dynamics \cite{maass1997networks,roy2019towards}. Unlike conventional artificial neural networks, SNNs process information through discrete spikes, making them naturally suitable for temporally structured signals and sparse asynchronous streams. This spike-based mechanism offers the potential for low-latency and energy-efficient computation \cite{rathi2021diet}. Recent studies have further shown that SNNs can achieve competitive performance in visual recognition and can be extended to broader visual perception tasks such as object localization, image segmentation, and event-based tracking \cite{zhou2022spikformer,baltes2023joint,zhang2025balif}. These advantages make SNNs a promising framework for efficient spatio-temporal visual understanding.

Dynamic Vision Sensors (DVS), as a representative neuromorphic sensing device, generate sparse and asynchronous event streams that are highly compatible with the spike-based computation of SNNs. However, large-scale DVS data collection and annotation remain costly, limiting the training of event-based SNNs \cite{gallego2020event}. To address this issue, transferring complementary knowledge from static RGB data to the event domain has become an effective strategy for improving event-based recognition \cite{zhan2024spiking}, as RGB images provide richer appearance cues and structural information for learning stronger event representations.

\begin{figure}[t]
  \centering
  \includegraphics[width=\linewidth]{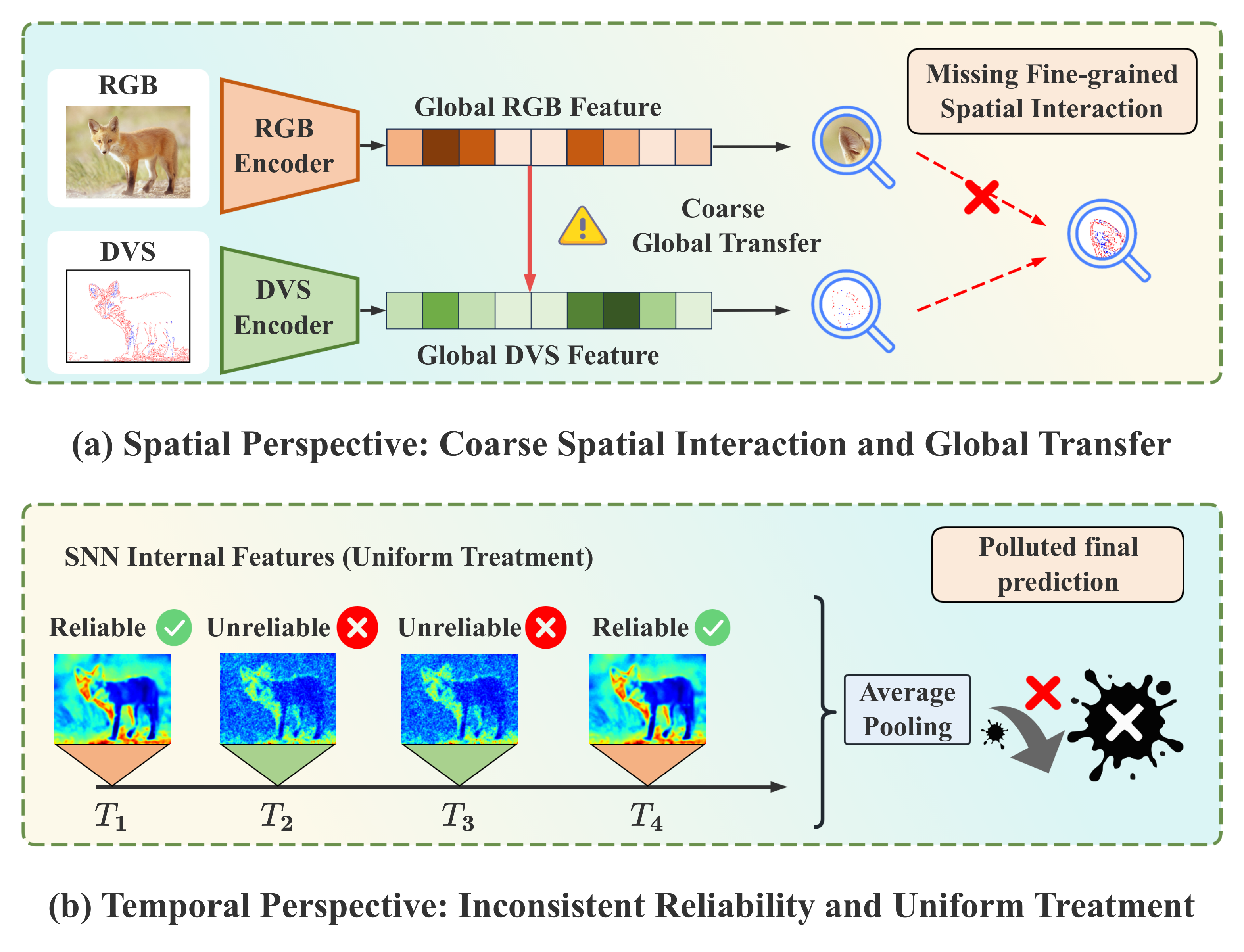}
  \caption{Limitations in existing RGB-to-event knowledge transfer methods. (a) Existing methods mainly rely on coarse global transfer, while lacking fine-grained spatial interaction between RGB and DVS features. (b) Timestep-wise predictions are often treated uniformly, although their reliability may vary, which can impair the final prediction.}
  \label{fig:motivation}
\end{figure}

Despite the effectiveness of RGB-assisted transfer, existing methods still suffer from limitations, as illustrated in Fig.~\ref{fig:motivation}. Most methods focus on coarse-level adaptation, such as global alignment, distillation, training strategies, or prompt-based adaptation \cite{wang2024event,xian2026rgb}. Fine-grained cross-modal interaction has recently been explored in hybrid trackers, where intermediate RGB and event features are fused bidirectionally \cite{liu2026istastrack}. However, such interaction is retained at inference time and tailored to dense prediction, whereas RGB-to-event recognition still relies mainly on coarse-level adaptation, limiting the exploitation of local correspondence and modality complementarity, which is crucial for event recognition with sparse structural cues.

Moreover, existing distillation strategies for SNNs usually treat multi-timestep outputs uniformly, without considering their varying reliability in RGB-assisted event recognition \cite{zuo2024self,qiu2024self}. However, different timesteps may contain different amounts of useful information, especially under sparse, noisy, or temporally unstable event inputs. While some timesteps provide reliable semantic cues, others may introduce ambiguous responses. Such imbalance is partly rooted in the event representation itself: dense event frames couple motion and appearance within a single time bin, and may therefore carry historical artifacts and semantic inconsistencies across timesteps \cite{chen2025mad}. Treating all predictions equally may weaken the transfer of RGB semantics to the event branch and limit the effectiveness of cross-modal supervision. Therefore, a more effective framework is needed to enhance cross-modal spatial interaction while providing reliable temporal guidance.

Motivated by these observations, we explore RGB-to-event transfer from spatial and temporal perspectives. A new \emph{Cross-Modal Mixture} (CM$^2$) framework is proposed, which exploits complementary RGB-DVS information through fine-grained interaction and reliable temporal guidance. Specifically, two modules, namely \emph{Cross-modal Feature Mixture} (CFM) and \emph{Cross-modal Logit Mixture} (CLM), are designed to perform region-wise feature recombination and reliable timestep-wise prediction mixing, respectively. Together, CM$^2$ provides an effective solution for RGB-to-event knowledge transfer. Extensive experiments on multiple RGB-to-event benchmarks demonstrate the effectiveness of our method and show competitive performance against existing approaches. The main contributions are as follows:

\begin{itemize}
\item We propose a novel \emph{Cross-modal Feature Mixture} (CFM) strategy that enhances fine-grained spatial interactions between the RGB and DVS modalities at intermediate layers, enabling effective knowledge transfer from RGB to event data. 
\item We propose a new \emph{Cross-modal Logit Mixture} (CLM) scheme that improves temporal robustness by selectively mixing reliable multi-timestep predictions from RGB and DVS as supervision, thereby ensuring strong performance during DVS-only inference.
\end{itemize}

\begin{figure*}[t]
  \centering
  \includegraphics[width=\textwidth]{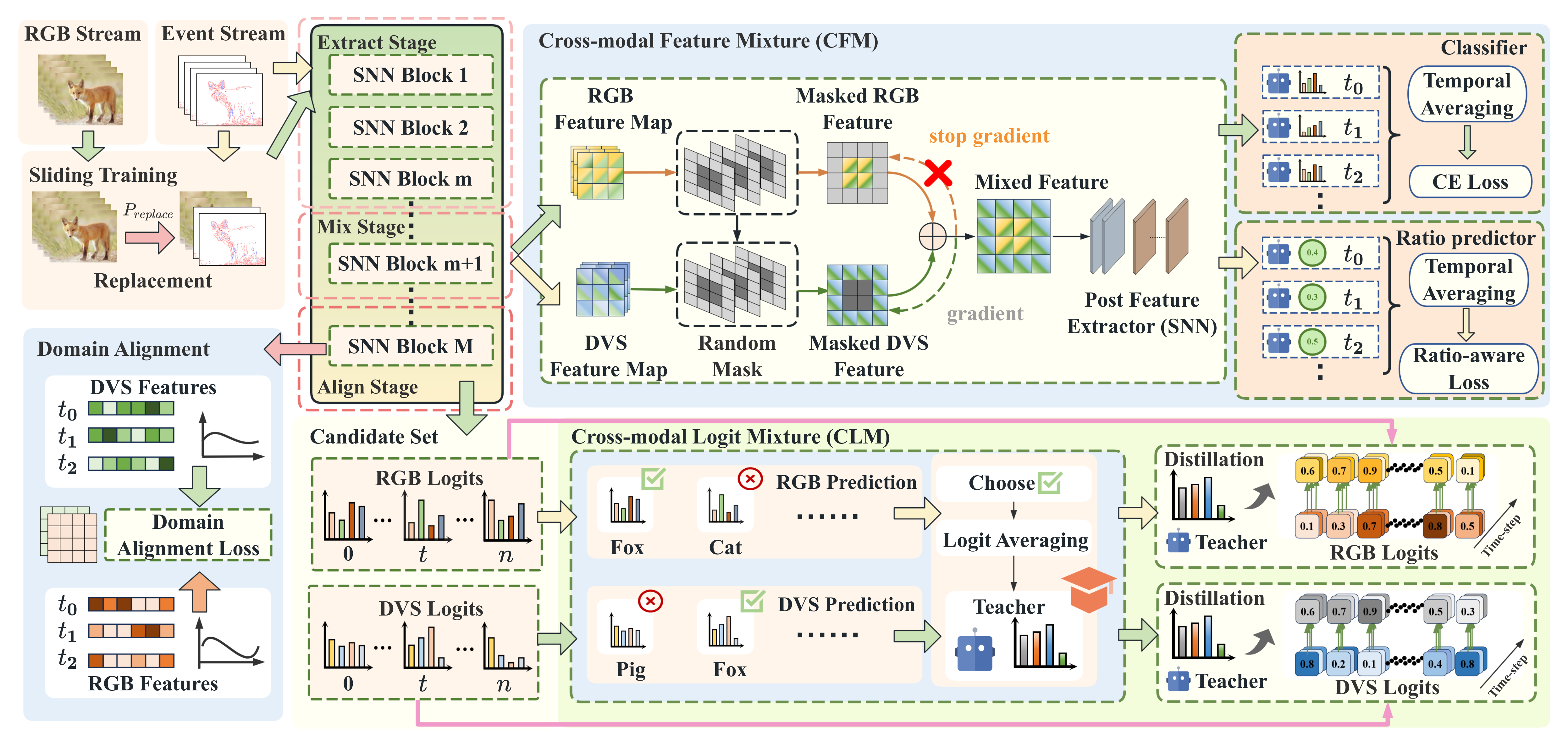}
  \caption{Overview of the proposed Cross-modal transfer framework. During training, paired RGB images and DVS event streams are fed into two branches for cross-modal feature learning. The proposed CFM performs masked spatial recombination between RGB and DVS features, while CLM constructs reliable temporal supervision from the RGB and DVS.}
  \label{fig:architecture}
\end{figure*}

\section{Related Work}
\subsection{Spiking Neural Networks}
Spiking neural networks (SNNs) process information through discrete spikes and explicitly model temporal dynamics. Early studies emphasized the importance of temporal structure in spiking activity \cite{gerstner1995time}, followed by classical neuron models such as Integrate-and-Fire (IF) \cite{gerstner2002spiking} and Leaky Integrate-and-Fire (LIF) \cite{gerstner2014neuronal}. Recent work further improves deep SNN training through suitable encoding and optimization strategies \cite{rathi2021diet}. In this work, we adopt the standard LIF neuron, formulated as
\begin{equation}
\begin{aligned}
\boldsymbol{u}^{t+1,l}
&=
\tau \boldsymbol{u}^{t,l}
\left(1-\boldsymbol{s}^{t,l}\right)
+
\boldsymbol{W}^{l}\boldsymbol{s}^{t+1,l-1},\\
\boldsymbol{s}^{t,l}
&=
H\!\left(\boldsymbol{u}^{t,l}-V_{\mathrm{th}}\right),
\end{aligned}
\end{equation}
where $\boldsymbol{u}^{t,l}$ and $\boldsymbol{s}^{t,l}$ denote the membrane potential and output spike at timestep $t$ in layer $l$, respectively. Here, $\tau$, $\boldsymbol{W}^{l}$, and $V_{\mathrm{th}}$ are the membrane decay factor, synaptic weights, and firing threshold, and $H(\cdot)$ denotes the Heaviside function.

\subsection{Cross-modal Transfer Learning}
Cross-modal transfer learning is effective for event-based vision, where data are sparse and costly to annotate. Existing studies mainly transfer semantic knowledge from frame-based images or vision-language models to the event domain. EventDance reduces the image--event gap through reconstruction-based modality bridging and multi-representation adaptation \cite{zheng2024eventdance}. EventBind learns unified event-image-text representations via hierarchical triple contrastive alignment \cite{zhou2024eventbind}, while OpenESS transfers open-vocabulary knowledge through frame-to-event distillation and text-to-event semantic consistency \cite{kong2024openess}. Although CutMix is not designed for event transfer, its region-level replacement strategy provides useful inspiration for cross-modal interaction \cite{yun2019cutmix}. Beyond semantic transfer, the complementarity between frames and events has also been exploited within a single task, where explicitly separating complementary from redundant cross-modal features was shown to improve fusion effectiveness \cite{yang2024fefdeblur}; such designs, however, rely on both modalities at inference time.

Our method is built upon a RGB-to-event knowledge transfer baseline \cite{he2024efficient}, which transfers RGB knowledge to DVS-based SNNs through global alignment, spatio-temporal regularization, and sliding training, enabling DVS-only inference. However, it still performs coarse transfer without modeling fine-grained local correspondence or timestep-wise prediction reliability. To address these limitations, we introduce CFM for region-wise RGB-DVS feature transfer and CLM, inspired by reliability-separated self-distillation \cite{zhao2025enhanced}, to construct reliable temporal supervision. Together, these modules provide fine-grained spatial interaction and reliable temporal guidance for event-based recognition.

\subsection{Knowledge Distillation}
Training deep spiking neural networks remains challenging due to non-differentiable spike activation and complex temporal dynamics. To address this issue, recent studies have introduced knowledge distillation into SNN training. Specifically, Xu et al. transfer rich supervision from teacher ANNs to deep SNNs through ANN--SNN joint training \cite{xu2023constructing}, while Guo et al. further combine ANN guidance with self-distillation and weight factorization for joint optimization of ANNs and SNNs \cite{guo2023joint}. LaSNN extends this line by performing attention-based layer-wise ANN-to-SNN distillation with multi-stage intermediate supervision \cite{hong2025lasnn}. Beyond teacher-guided transfer, Xu et al. incorporate biologically inspired knowledge distillation with connection pruning to optimize sparse SNN structures \cite{xu2024reversing}, and Ding et al. exploit the temporal decomposition of SNNs to perform self-distillation between strong and weak timestep-wise submodels \cite{ding2025synergy}. Despite these advances, existing methods mainly focus on ANN-to-SNN transfer, structural optimization, or generic temporal self-distillation, while the inconsistent reliability of multi-timestep predictions remains relatively underexplored.

\section{Methodology}

To train an efficient spiking neural network for event-based recognition, a novel mixture strategy is introduced into the framework of cross-modal knowledge transfer.
Two key modules are designed,  namely \emph{Cross-modal Feature Mixture} (CFM) and \emph{Cross-modal Logit Mixture} (CLM), which enhance local spatial interaction and temporal robustness, respectively.

\subsection{Overall Architecture}
As illustrated in Fig.~\ref{fig:architecture}, the proposed framework follows a cross-modal two-stream paradigm. During training, paired RGB images and DVS event streams are drawn from the same category rather than the same instance and fed into the corresponding SNN branches. The sliding strategy \cite{he2024efficient} is applied in the RGB branch throughout the training process. Within our framework, the proposed CFM module performs region-wise cross-modal recombination to generate mixed representations, which can effectively enhance the local spatial complementarity. Meanwhile, the mixed features and the original event ones are aligned in a shared representation space through domain alignment and spatio-temporal regularization. On top of this transfer process, another CLM module constructs a reliability-aware teacher by mixing the correct temporal predictions from RGB and DVS branches, which can regularize unstable timestep-wise outputs. The RGB branch, CFM, CLM, mixed classifier, and ratio prediction head are used only to shape the DVS representation during training. During inference, all training-only transfer components are removed and only the DVS branch is retained.

\subsection{Cross-modal Feature Mixture}
To enhance fine-grained cross-modal interaction, we introduce a \emph{Cross-modal Feature Mixture} (CFM) module at the intermediate feature level. The RGB and DVS inputs are projected into a shared feature space, where a random spatial mask guides region-wise feature recombination. This process selectively integrates RGB cues while preserving DVS information, enabling effective cross-modal interaction.

Let $\mathbf{x}^{r}_{t}$ and $\mathbf{x}^{d}_{t}$ denote the raw RGB input and the DVS input at timestep $t$, respectively. We extract the intermediate feature maps from the \emph{fourth layer from the end} of the backbone, and denote them by $\mathbf{F}_{t}^{r}\in\mathbb{R}^{C\times H\times W}$ and $\mathbf{F}_{t}^{d}\in\mathbb{R}^{C\times H\times W}$ for the RGB and DVS streams, respectively. Both modalities are processed by a shared front-end extractor $f_{\text{pre}}(\cdot)$:
\begin{equation}
\mathbf{F}_{t}^{r}=f_{\text{pre}}(\mathbf{x}^{r}_{t}), \qquad
\mathbf{F}_{t}^{d}=f_{\text{pre}}(\mathbf{x}^{d}_{t}).
\end{equation}

\noindent\textbf{Region-wise cross-modal recombination.}
For each sample, we generate a random binary spatial mask $\mathbf{M}\in\{0,1\}^{1\times H\times W}$, shared across all timesteps, to determine which local regions are taken from the RGB feature and which are retained from the DVS feature. Specifically, the mask is defined as,
\begin{equation}
\mathbf{M}(u,v)=
\begin{cases}
1, & (u,v)\in\Omega,\\
0, & \text{otherwise},
\end{cases}
\end{equation}
where $\Omega$ denotes the randomly sampled rectangular region on the feature map. Its size and position are randomly determined during training, so that the model is exposed to diverse cross-modal spatial configurations.

Based on the generated spatial mask, we construct the mixed feature as,
\begin{equation}
\mathbf{F}_{t}^{m}
=
\mathbf{M}\odot \operatorname{sg}(\mathbf{F}_{t}^{r})
+
(1-\mathbf{M})\odot \mathbf{F}_{t}^{d},
\end{equation}
where $\odot$ denotes element-wise multiplication and $\operatorname{sg}(\cdot)$ is the stop-gradient operator. In this way, RGB spatial cues are injected into selected local regions of the DVS representation rather than being uniformly fused over the entire feature map, thereby enhancing fine-grained cross-modal complementarity.Unlike concatenation or addition, CFM uses hard spatial replacement to preserve local modality identity. The mixed feature serves as a structured cross-modal transfer signal rather than an inference-time fusion representation.

\noindent\textbf{Mixture branch supervision.}
The mixed features are then fed into the subsequent network to produce corresponding logits for final prediction as,
\begin{equation}
\mathbf{z}_{t}^{m}=f_{\text{cls}}\!\left(f_{\text{post}}(\mathbf{F}_{t}^{m})\right), \qquad
\bar{\mathbf{z}}^{m}=\frac{1}{T}\sum_{t=1}^{T}\mathbf{z}_{t}^{m},
\end{equation}
where $f_{\text{post}}(\cdot)$ and $f_{\text{cls}}(\cdot)$ denote the subsequent feature processing stage and the classification head, respectively. Thus, this mixture branch is supervised by
\begin{equation}
\mathcal{L}_{\text{mix}}=\mathcal{L}_{\text{ce}}(\bar{\mathbf{z}}^{m},y).
\end{equation}
However, mixing dual-modal features without additional supervision cannot guarantee that the model learns complementary information. To better guide learning under the stochastic mixing configuration,  we further introduce a ratio-aware auxiliary loss.This lightweight self-supervised loss is derived from the sampled mask and encourages the mixed feature to preserve its RGB/DVS composition, preventing the mixed branch from ignoring the mask. Let

\begin{equation}
r=\frac{1}{HW}\sum_{u=1}^{H}\sum_{v=1}^{W}\mathbf{M}(u,v),
\end{equation}
be the actual RGB proportion of the mask, and let $\hat r$ be the predicted ratio. The corresponding loss is,
\begin{equation}
\mathcal{L}_{\text{ratio}}=\|\hat r-r\|_2^2.
\end{equation}

\subsection{Spatio-temporal Constraints}
To mitigate the cross-modal gap during feature mixture, two alignment constraints are inserted at the final stage of the SNN, as this gap is known to impede RGB--event feature fusion \cite{fu2026edvd}.
Since membrane potentials preserve richer pre-spike information than binary spikes, we use the penultimate-layer membrane potentials as the common representation space for alignment. For each training minibatch of size $B$, every DVS sample is paired with a randomly sampled RGB image from the same class, and we denote their vectorized penultimate-layer membrane potentials at timestep $t$ by $\mathbf{V}^{r}_{i,t}, \mathbf{V}^{d}_{i,t}\in\mathbb{R}^{D}$.

\noindent\textbf{Domain alignment.}
The RGB and DVS representations have different statistical
properties, making direct feature-wise matching less suitable
for cross-modal alignment. Instead, we adopt CKA~\cite{cka}
to align the similarity relationships between samples in the
two feature spaces.

Stacking the class-paired samples across the minibatch, let $\mathbf{V}^{r}_{t}, \mathbf{V}^{d}_{t}\in\mathbb{R}^{B\times D}$ denote the matrices whose $i$-th rows are $\mathbf{V}^{r}_{i,t}$ and $\mathbf{V}^{d}_{i,t}$ ($y_i^{r}=y_i^{d}$), respectively. The linear
Gram matrices of the two modalities are defined as
\begin{equation}
\mathbf{K}^{r}_{t}=\mathbf{V}^{r}_{t}{\mathbf{V}^{r}_{t}}^{\top},
\qquad
\mathbf{K}^{d}_{t}=\mathbf{V}^{d}_{t}{\mathbf{V}^{d}_{t}}^{\top},
\end{equation}
where each entry measures the similarity between two samples
within the same modality. We then introduce the centering matrix
$\mathbf{H}=\mathbf{I}-\frac{1}{B}\mathbf{1}\mathbf{1}^{\top}$
to obtain the centered Gram matrices
$\mathbf{K}^{r}_{c,t}=\mathbf{H}\mathbf{K}^{r}_{t}\mathbf{H}$,
$\mathbf{K}^{d}_{c,t}=\mathbf{H}\mathbf{K}^{d}_{t}\mathbf{H}$.
The CKA similarity is defined as
\begin{equation}
\mathop{\mathrm{CKA}}\big(\mathbf{V}^{r}_{t},\mathbf{V}^{d}_{t}\big)
=
\frac{\big\langle \mathbf{K}^{r}_{c,t},\,\mathbf{K}^{d}_{c,t}\big\rangle_{F}}
{\big\|\mathbf{K}^{r}_{c,t}\big\|_{F}\,
 \big\|\mathbf{K}^{d}_{c,t}\big\|_{F}}
\in[0,1],
\end{equation}
which measures the similarity between the two centered Gram
matrices and equals one when they share the same similarity
structure. Unlike $\ell_2$ or cosine alignment, CKA is invariant
to global translation, isotropic scaling, and orthogonal
transformations of the feature representations. This allows
the two modalities to retain their individual feature
characteristics while maintaining consistent relationships
between samples. With the class-paired minibatch matrices $\mathbf{V}^{r}_{t}$ and $\mathbf{V}^{d}_{t}$, the cross-modal alignment objective across all timesteps is defined as
\begin{equation}
\mathcal{L}_{\mathrm{DA}}
=
\frac{1}{T}\sum_{t=1}^{T}
\mathcal{L}^{t}_{\mathrm{DA}},
\qquad
\mathcal{L}^{t}_{\mathrm{DA}}
=
1-\mathop{\mathrm{CKA}}\big(\mathbf{V}^{r}_{t},\mathbf{V}^{d}_{t}\big),
\end{equation}
which encourages consistent cross-modal representation geometry at each timestep.

The alignment constraint is applied at the penultimate layer,
after the CFM stage. In this way, CFM first performs local
feature recombination, while CKA subsequently aligns the
resulting representations. Applying the constraint after
feature mixing allows the model to preserve local cross-modal
differences during feature recombination while reducing the
representation gap at the deeper layer. This design is
supported by the position ablation in
Table~\ref{tab:ablation_layer_position}. Since the alignment
is computed using batch-wise Gram matrices, it introduces
no additional learnable parameters.

\noindent\textbf{Temporal regularization.}
Different timesteps may provide different amounts of discriminative information. To account for this variation, we assign a learnable coefficient $\theta_t$ to each timestep to balance cross-modal alignment and event-specific classification. Specifically, we introduce complementary temporal weights for the two objectives. The regularized domain alignment loss and the DVS classification loss are defined as
\begin{equation}
\label{eq:rda}
\begin{aligned}
\mathcal{L}_{\mathrm{RDA}}
&=
\frac{1}{T}\sum_{t=1}^{T}
\sigma(\theta_t)\mathcal{L}^{t}_{\mathrm{DA}},
\\
\mathcal{L}_{\mathrm{dvs}}
&=
\frac{1}{T}\sum_{t=1}^{T}
\big(1-\sigma(\theta_t)\big)
\mathcal{L}^{t}_{\mathrm{CLS}_d},
\end{aligned}
\end{equation}
where $\sigma(\cdot)$ denotes the sigmoid function, $\mathcal{L}^{t}_{\mathrm{DA}}=1-\mathrm{CKA}(\mathbf{V}^{r}_{t},\mathbf{V}^{d}_{t})$, and $\mathcal{L}^{t}_{\mathrm{CLS}_d}$ denotes the DVS-branch classification loss at timestep $t$.

The coefficients are optimized jointly with the network parameters, allowing the relative contributions of the two objectives to vary across timesteps. In this way, the model adaptively balances cross-modal alignment and event-specific supervision without requiring a manually designed temporal weighting schedule.

\subsection{Cross-modal Logit Mixture}
Beyond the local-level spatial feature mixture in previous sections, we further leverage a temporal mixing strategy at the global timestep level.Inspired by the reliability-separated self-distillation strategy\cite{zhao2025enhanced}, our \emph{Cross-modal Logit Mixture} (CLM) module extends this idea from the single-model teacher aggregation to a cross-modal temporal setting. 
Specifically, instead of constructing teacher signals from multiple classifiers or auxiliary branches within a single network, CLM explicitly performs \emph{cross-modal logit mixture} over the timestep-wise predictions of the RGB and DVS streams. The logits produced by the two modalities at different timesteps are jointly treated as a cross-modal candidate pool, from which reliable predictions are selected and mixed to form the teacher logits. In this way, CLM not only captures temporal reliability, but also exploits the complementary predictive cues between RGB and DVS modalities. The resulting mixed teacher is then used to distill the timestep-wise logits of both streams via an MSE objective. Therefore, CLM serves as an auxiliary supervision term on top of the RGB and DVS classification losses, together with the spatial-mixture classification loss used for overall training.

For the $i$-th training sample, let $\{\mathbf{z}^{r}_{t,i}\}_{t=1}^{T}$ and $\{\mathbf{z}^{d}_{t,i}\}_{t=1}^{T}$ denote the timestep-wise logits produced by the RGB and DVS streams, respectively, where $T$ is the total number of timesteps. These timestep-wise predictions are used to construct the reliability-aware teacher for temporal self-distillation.

\noindent\textbf{Reliability-aware teacher.}
We first collect the timestep-wise predictions from the RGB and DVS streams into a candidate set for reliability check,
\begin{equation}
\mathcal{C}_{i}
=
\left\{\mathbf{z}^{r}_{t,i}\right\}_{t=1}^{T}
\cup
\left\{\mathbf{z}^{d}_{t,i}\right\}_{t=1}^{T}.
\end{equation}

Given the ground-truth label $y_i$, only those candidates whose predicted category matches $y_i$ are regarded as reliable. Here, each candidate $\mathbf{c}_{k,i}\in\mathcal{C}_{i}$ corresponds to one timestep-wise logit vector taken from either the RGB stream $\{\mathbf{z}^{r}_{t,i}\}_{t=1}^{T}$ or the DVS stream $\{\mathbf{z}^{d}_{t,i}\}_{t=1}^{T}$. We then define a binary reliability indicator for each candidate as
\begin{equation}
m_{k,i}
=
\mathbf{1}\!\left[\arg\max(\mathbf{c}_{k,i})=y_i\right].
\end{equation}

If at least one reliable candidate exists, the reliability-aware teacher $\tilde{\mathbf{z}}_{i}$ is constructed by averaging all reliable candidates,
\begin{equation}
\tilde{\mathbf{z}}_{i}
=
\frac{\sum_k m_{k,i}\mathbf{c}_{k,i}}{\sum_k m_{k,i}},
\qquad \text{if } \sum_k m_{k,i} > 0.
\end{equation}

Otherwise, when none of the candidates is correct, i.e. no reliable teacher is available for the current sample, the corresponding distillation loss is omitted. In this way, CLM forms the teacher only from temporally or modally reliable outputs, while automatically excluding unreliable predictions from the self-distillation process.

\noindent\textbf{Distillation objective.}
Given the reliability-aware teacher $\tilde{\mathbf{z}}_{i}$ for the $i$-th sample, we distill both the RGB and DVS streams toward it in the logit space. Specifically, the per-sample RGB and DVS distillation losses are defined as the mean squared error between the timestep-wise logits and the detached teacher:

\begin{equation}
\begin{aligned}
\mathcal{L}_{\text{rgb},i}
&=
\frac{1}{T}\sum_{t=1}^{T}
\left\|
\mathbf{z}^{r}_{t,i}-\operatorname{sg}(\tilde{\mathbf{z}}_{i})
\right\|_2^2,\\
\mathcal{L}_{\text{dvs},i}
&=
\frac{1}{T}\sum_{t=1}^{T}
\left\|
\mathbf{z}^{d}_{t,i}-\operatorname{sg}(\tilde{\mathbf{z}}_{i})
\right\|_2^2 ,
\end{aligned}
\end{equation}

where $\operatorname{sg}(\cdot)$ denotes the stop-gradient operator.

Let $\mathcal{V}=\{i:\sum_k m_{k,i}>0\}$ denote the set of samples with valid teachers. The CLM loss is computed only over samples in $\mathcal{V}$:
\begin{equation}
\mathcal{L}_{\text{CLM}}
=
\frac{1}{|\mathcal{V}|}\sum_{i\in\mathcal{V}}\mathcal{L}_{\text{rgb},i}
+
\frac{1}{|\mathcal{V}|}\sum_{i\in\mathcal{V}}\mathcal{L}_{\text{dvs},i}.
\end{equation}

The RGB and DVS distillation terms are weighted by the CLM coefficient. Samples without valid teachers are excluded from $\mathcal{L}_{\text{CLM}}$. This objective aligns timestep-wise predictions with reliable supervision, improving temporal consistency and robustness.

\subsection{Sliding Training and Overall Objective}

To stabilize the transition from static-dominant learning to event-dominant learning, we adopt sliding training~\cite{he2024efficient} during the training stage. The RGB input is progressively replaced by the corresponding event representation with probability
\begin{equation}
P_{\text{replace}}
=
\left(
\frac{b_i + e_c \cdot b_l}{e_s \cdot b_l}
\right)^3,
\end{equation}
where $b_i$ is the batch index, $b_l$ is the number of batches per epoch, $e_c$ is the current epoch, and $e_s$ is the epoch at which the transfer-assisted stage ends.

Let $\bar{\mathbf{z}}^{r}$ denote the temporally averaged logits of the RGB branch. The RGB classification loss is defined as
\begin{equation}
\mathcal{L}_{\mathrm{rgb}}=\mathcal{L}_{\mathrm{ce}}(\bar{\mathbf{z}}^{r},y).
\end{equation}

The DVS classification loss $\mathcal{L}_{\mathrm{dvs}}$ and the regularized domain alignment loss $\mathcal{L}_{\mathrm{RDA}}$ are defined in~\eqref{eq:rda}. The overall training objective is formulated as
\begin{equation}
\label{eq:overall}
\begin{aligned}
\mathcal{L}
={}&
\mathcal{L}_{\mathrm{rgb}}
+
\mathcal{L}_{\mathrm{dvs}}
+
\lambda_{\mathrm{m}}\mathcal{L}_{\mathrm{mix}}
+
\lambda_{\mathrm{r}}\mathcal{L}_{\mathrm{ratio}}
\\
&\quad+
\lambda_{\mathrm{l}}\mathcal{L}_{\mathrm{CLM}}
+
\lambda_{\mathrm{a}}\mathcal{L}_{\mathrm{RDA}},
\end{aligned}
\end{equation}
where $\lambda_{\mathrm{m}}$, $\lambda_{\mathrm{r}}$, $\lambda_{\mathrm{l}}$, and $\lambda_{\mathrm{a}}$ are balancing coefficients for mixed-sample classification, ratio prediction, cross-modal logit mixture, and domain alignment, respectively. When temporal regularization is disabled, $\mathcal{L}_{\mathrm{RDA}}$ is replaced by $\mathcal{L}_{\mathrm{DA}}$, and $\mathcal{L}_{\mathrm{dvs}}$ is computed using the standard DVS classification objective.

\begin{table*}[t]
\centering
\caption{Comparison between the proposed method and existing works. Bold and underlined items indicate the best and second-best results, respectively. $^*$ denotes the reproduced result of the corresponding method under our experimental setting.}
\label{tab:comparison_main}
\small
\renewcommand{\arraystretch}{0.9}
\setlength{\tabcolsep}{3pt}

\resizebox{\textwidth}{!}{%
\begin{tabular}{cllcccl}
\toprule
Dataset & Type & Method & Venue & Arch. & T & Acc. \\
\midrule

\multirow[c]{11}{*}{N-Caltech101}
& \multirow[c]{2}{*}{Data augmentation}
& NDA \cite{li2022neuromorphic}
& ECCV'22 & VGGSNN & 10 & 78.2 \\
&
& EventMixer \cite{shen2023eventmix}
& Inf. Sci.'23 & ResNet-18 & 10 & 79.5 \\

\cmidrule(lr){2-7}
&
\multirow[c]{5}{*}{Efficient training}
& TET \cite{deng2022temporal}
& ICLR'22 & VGGSNN & 10 & 79.27 \\
&
& TCJA-TET \cite{zhu2024tcja}
& TNNLS'24 & CombinedSNN & 14 & 82.5 \\
&
& TKS \cite{dong2024temporal}
& TAI'24 & VGGSNN & 10 & 84.1 \\
&
& ETC \cite{zhao2025improving}
& PR'25 & VGGSNN & 10 & 85.53 \\
&
& TMC \cite{yan2025training}
& ICML'25 & VGGSNN & 10 & 86.03 \\

\cmidrule(lr){2-7}
&
\multirow[c]{4}{*}{Transfer learning}
& R2ETL with TCKA \cite{zhan2024spiking}
& TIP'24 & VGGSNN & 10 & 82.70 \\
&
& Knowledge-Transfer \cite{he2024efficient}
& AAAI'24 & VGGSNN & 10 & 93.45 \\
&
& CKD \cite{ye2025cross}
& ICME'25 & VGGSNN & 10 & \underline{96.71} \\
&
& CM$^2$ (Ours)
& -- & VGGSNN & 10 & \textbf{97.93} \\

\midrule

\multirow[c]{4}{*}{CEP-DVS}
& Efficient training
& TET \cite{deng2022temporal}
& ICLR'22 & ResNet-18 & 6 & 25.05 \\

\cmidrule(lr){2-7}
&
Data extension
& Ev2Vid \cite{rebecq2019high}
& TPAMI'19 & ResNet-18 & 6 & \underline{31.20} \\

\cmidrule(lr){2-7}
&
\multirow[c]{2}{*}{Transfer learning}
& Knowledge-Transfer \cite{he2024efficient}
& AAAI'24 & ResNet-18 & 6 & 30.50 \\
&
& CM$^2$ (Ours)
& -- & ResNet-18 & 6 & \textbf{32.95} \\

\midrule

\multirow[c]{4}{*}{N-Omniglot}
& Efficient training
& Plain \cite{li2022n}
& Sci. Data'22 & SCNN & 12 & 60.0 \\

\cmidrule(lr){2-7}
&
\multirow[c]{3}{*}{Transfer learning}
& Knowledge-Transfer \cite{he2024efficient}
& AAAI'24 & SCNN & 12 & \textbf{63.60} \\
&
& Knowledge-Transfer$^*$ \cite{he2024efficient}
& AAAI'24 & SCNN & 12 & 60.69$^*$ \\
&
& CM$^2$ (Ours)
& -- & SCNN & 12 & \underline{63.16} \\

\midrule

\multirow[c]{5}{*}{Mini N-ImageNet}
& \multirow[c]{2}{*}{Data augmentation}
& EventRPG \cite{sun2024eventrpg}
& ICLR'24
& SEW-ResNet-18
& 10
& 40.09 \\
&
& Noise-Injection \cite{kowalczyk2025noise}
& CVPR'25
& ResNet-18
& 10
& 40.32 \\

\cmidrule(lr){2-7}
&
Pre-training
& EventPretrain \cite{zhu2025eventpretrain}
& ACM MM'25
& Swin-Transformer
& --
& \underline{47.64} \\

\cmidrule(lr){2-7}
&
\multirow[c]{2}{*}{Transfer learning}
& Knowledge-Transfer \cite{he2024efficient}
& AAAI'24
& SEW-ResNet-18
& 10
& 43.16 \\
&
& CM$^2$ (Ours)
& --
& SEW-ResNet-18
& 10
& \textbf{49.05} \\

\bottomrule
\end{tabular}%
}
\end{table*}

\section{Experiments}

We evaluate our method on widely used event-based recognition benchmarks, including N-Caltech101 \cite{orchard2015converting}, N-Omniglot \cite{li2022n}, CEP-DVS \cite{deng2021learning} and Mini N-ImageNet\cite{kim2021nimagenet}.

\subsection{Experimental Settings}
For fair comparison, we follow the baseline setting in \cite{he2024efficient} and keep the dataset-specific preprocessing and backbone configurations consistent. Event streams are accumulated into frame representations and resized to $48\times48$ for N-Caltech101 and CEP-DVS, and to $28\times28$ for N-Omniglot. For Mini N-ImageNet, the input resolution is kept at $224\times224$. We use VGGSNN with 10 timesteps for N-Caltech101, Spiking-ResNet18 with 6 timesteps for CEP-DVS, SCNN with 12 timesteps for N-Omniglot, and SEW-ResNet18 with 10 timesteps for Mini N-ImageNet. Static RGB images are encoded by direct coding and converted into the HSV color space to reduce the appearance gap between RGB and event data. To match the dual-polarity event format, the value channel is replicated and static images are uniformly duplicated across timesteps. The models are trained for 300 epochs on N-Caltech101, 200 epochs on CEP-DVS, 50 epochs on N-Omniglot, and 110 epochs on Mini N-ImageNet.During inference, only the DVS branch is retained, and the final classification decision is determined by averaging the output logits across all timesteps.All experiments are implemented within the BrainCog framework \cite{zeng2023braincog}.

\subsection{Comparison with the State-of-the-Art}
The quantitative comparisons on N-Caltech101, CEP-DVS, N-Omniglot, and Mini N-ImageNet are reported in Table~\ref{tab:comparison_main}. Following the protocol in \cite{he2024efficient}, we organize the compared methods according to their technical categories, including data augmentation, efficient training, pre-training, and transfer learning. Overall, our method achieves the best performance on N-Caltech101, CEP-DVS, and Mini N-ImageNet, and obtains competitive results on N-Omniglot, demonstrating the effectiveness of our proposed cross-modal mixture (CM$^2$) framework for event-based recognition.

On N-Caltech101, we compare our method with representative approaches from different categories, including NDA \cite{li2022neuromorphic}, EventMixer \cite{shen2023eventmix}, TET \cite{deng2022temporal}, TCJA-TET \cite{zhu2024tcja}, TKS \cite{dong2024temporal}, ETC \cite{zhao2025improving}, TMC \cite{yan2025training}, R2ETL with TCKA \cite{zhan2024spiking}, Knowledge-Transfer \cite{he2024efficient}, and CKD \cite{ye2025cross}. Under the VGGSNN architecture with 10 timesteps, our method achieves 97.93\% accuracy, which is the best result among all compared methods. In particular, it improves over the transfer-based baseline Knowledge-Transfer \cite{he2024efficient} by 4.48\% and further surpasses the recent cross-modal transfer method CKD \cite{ye2025cross} by 1.22\%. Compared with efficient-training methods such as TMC \cite{yan2025training} and ETC \cite{zhao2025improving}, our method achieves gains of 11.90\% and 12.40\%, respectively. These results show that the proposed cross-modal spatial complementation and Cross-modal Logit Mixture provide more effective supervision than pure data augmentation, efficient training, or existing transfer-based strategies.

On CEP-DVS, where fewer comparable results are available, our method reaches 32.95\% accuracy under ResNet-18 with 6 timesteps. This result outperforms Ev2Vid \cite{rebecq2019high} by 1.75\% and improves over Knowledge-Transfer \cite{he2024efficient} by 2.45\%, showing that the proposed method remains effective on paired image-event data with a larger modality gap. On N-Omniglot, our method achieves 63.16\%. Although this is slightly lower than the 63.60\% reported by Knowledge-Transfer \cite{he2024efficient}, it is clearly higher than the reproduction result (60.69\%) obtained using their released model and codes under the same settings, and it also surpasses the plain SCNN baseline reported in \cite{li2022n}. On Mini N-ImageNet, our method achieves 49.05\% accuracy , outperforming EventRPG, Noise-Injection, EventPretrain, and the reproduced Knowledge-Transfer baseline.This result indicates that the proposed method still provides a more effective transfer scheme in our controlled comparison. Since N-Omniglot is a few-shot neuromorphic dataset with limited samples per class, the improvement brought by transfer is naturally more constrained than on N-Caltech101 and CEP-DVS. Nevertheless, the overall results across the four benchmarks demonstrate that our method delivers stable and strong transfer performance.


\begin{table}[!t]
\centering
\caption{Ablation of the mixing branch and its auxiliary losses.}
\label{tab:ablation_ratio}
\small
\setlength{\tabcolsep}{4pt}
\begin{tabular}{lcccc}
\toprule
Dataset & Mixing & Mix cls. & Ratio loss & Top-1 (\%) \\
\midrule
\multirow{4}{*}{N-Caltech101}
& -            & -            & -            & 95.17 \\
& \(\checkmark\) & \(\checkmark\) & -            & 97.36 \\
& \(\checkmark\) & -            & \(\checkmark\) & 97.47 \\
& \(\checkmark\) & \(\checkmark\) & \(\checkmark\) & \textbf{97.93} \\
\bottomrule
\end{tabular}
\end{table}

\begin{table}[!t]
\centering
\caption{Ablation study on the relative insertion positions of Feature Mixture and Domain Alignment on N-Caltech101 using VGGSNN.}
\label{tab:ablation_layer_position}
\small
\renewcommand{\arraystretch}{0.9}
\setlength{\tabcolsep}{10pt}
\begin{tabular}{ccc}
\toprule
Feature Mixture & Domain Alignment & Accuracy (\%) \\
\midrule
Pre  & Post & \textbf{97.93} \\
Pre  & Pre  & 97.01 \\
Post & Post & 95.86 \\
Post & Pre  & 95.05 \\
\bottomrule
\end{tabular}
\end{table}

\begin{table}[!t]
\centering
\caption{Ablation experimental results of CFM and CLM with baseline transfer modules on N-Caltech101 and CEP-DVS.}
\label{tab:ablation_with_without_baseline}
\small
\renewcommand{\arraystretch}{0.9}
\setlength{\tabcolsep}{4pt}
\begin{tabular}{ccccccc}
\toprule
Dataset & DAL & TR & ST & CFM & CLM & Accuracy (\%) \\
\midrule

\multirow{10}{*}{N-Caltech101}
& \checkmark & -          & -          & -          & -          & 89.31 \\
& \checkmark & \checkmark & -          & -          & -          & 92.64 \\
& -          & -          & \checkmark & -          & -          & 92.29 \\
& \checkmark & \checkmark & \checkmark & -          & -          & 93.45 \\
& \checkmark & \checkmark & \checkmark & -          & \checkmark & 95.17 \\
& \checkmark & \checkmark & \checkmark & \checkmark & -          & 96.89 \\
& \checkmark & -          & -          & \checkmark & \checkmark & 91.37 \\
& \checkmark & \checkmark & -          & \checkmark & \checkmark & 94.36 \\
& -          & -          & \checkmark & \checkmark & \checkmark & 96.32 \\
& \checkmark & \checkmark & \checkmark & \checkmark & \checkmark & \textbf{97.93} \\

\midrule

\multirow{4}{*}{CEP-DVS}
& \checkmark & \checkmark & \checkmark & -          & -          & 30.50 \\
& \checkmark & \checkmark & \checkmark & \checkmark & -          & 32.40 \\
& \checkmark & \checkmark & \checkmark & -          & \checkmark & 31.50 \\
& \checkmark & \checkmark & \checkmark & \checkmark & \checkmark & \textbf{32.95} \\

\bottomrule
\end{tabular}
\end{table}

\begin{table}[t]
\centering
\caption{Mechanism ablation of CFM against alternative mixing strategies on N-Caltech101 using VGGSNN.}
\label{tab:ablation_cfm_mechanism}
\small
\renewcommand{\arraystretch}{1.02}
\setlength{\tabcolsep}{5pt}
\begin{tabular}{llcc}
\toprule
Mixing Variant & Removed Factor & Best (\%) & $\Delta$ (\%) \\
\midrule
Unpaired RGB   & Semantic correspondence & 88.62 & $-$9.31 \\
Same-modality  & Cross-modal cues        & 93.68 & $-$4.25 \\
Scatter mix    & Spatial coherence       & 94.71 & $-$3.22 \\
Global mix     & Spatial locality        & 94.94 & $-$2.99 \\
\midrule
CFM (Ours)     & None (local cross-modal)& \textbf{97.93} & -- \\
\bottomrule
\end{tabular}
\end{table}

\begin{table}[t]
\centering
\caption{Mechanism ablation of CLM against alternative temporal distillation strategies on N-Caltech101 using VGGSNN. All variants share the same CFM setup and distillation weight.}
\label{tab:ablation_clm_mechanism}
\small
\renewcommand{\arraystretch}{1.02}
\setlength{\tabcolsep}{0pt}
\begin{tabular*}{\columnwidth}{@{\extracolsep{\fill}}llcc}
\toprule
Variant & Difference from CLM & Best (\%) & $\Delta$ (\%) \\
\midrule
DVS-only teacher   & Single-modality pool  & 94.71 & $-$3.22 \\
Confidence select. & Top-50\% conf., no GT & 94.83 & $-$3.10 \\
Uniform avg.       & No correctness filter & 95.17 & $-$2.76 \\
\midrule
CLM (Ours)         & Cross-modal filtered  & \textbf{97.93} & -- \\
\bottomrule
\end{tabular*}
\end{table}

\subsection{Ablation Study}
We perform a series of systematic ablation experiments to demonstrate the superiority and effectiveness of our method over the baseline method, i.e. Knowledge-Transfer \cite{he2024efficient}.

\noindent\textbf{Ratio Loss.}
We evaluate the mixing branch and its auxiliary supervision on N-Caltech101 using VGGSNN, as summarized in Table~\ref{tab:ablation_ratio}. Compared with the no-mixing baseline at 95.17\%, enabling the mixing branch with mixed-sample classification raises accuracy to 97.36\%, while using ratio supervision alone reaches 97.47\%. Because the ratio loss explicitly supervises the proportion of RGB regions inside the mixed feature map, it prevents the mixed branch from ignoring the spatial mask and encourages explicit modeling of cross-modal feature composition. Combining both objectives further lifts DVS-only recognition to 97.93\%, confirming that feature-composition supervision and category supervision act complementarily in CFM.

\noindent\textbf{Relative Positions of Feature Mixture and Domain Alignment.} We investigate the impact of the positions of Feature Mixture and Domain Alignment on N-Caltech101 using VGGSNN, with results shown in Table~\ref{tab:ablation_layer_position}. Here, \emph{Pre} and \emph{Post} denote earlier and deeper feature stages in the backbone. The best performance is achieved by applying Feature Mixture at the \emph{Pre} stage and Domain Alignment at the \emph{Post} stage, indicating that early cross-modal interaction and deeper feature alignment are more suitable for improving transfer performance.

\noindent\textbf{Effect of CFM and CLM under Different Transfer Settings.}
We further investigate the relationship between the proposed CM$^2$ framework and the transfer modules adopted in the baseline method, including domain alignment (DAL), temporal regularization (TR), and sliding training (ST). As shown in Table~\ref{tab:ablation_with_without_baseline}, the baseline modules alone already improve the performance progressively from 89.31\% (DAL only) to 92.64\% (DAL+TR) and 93.45\% (DAL+TR+ST). More importantly, after introducing CM$^2$, the accuracy is consistently further improved under different settings, reaching 91.37\%, 94.36\%, and 96.32\% when combined with DAL, DAL+TR, and ST, respectively, which corresponds to gains of 2.06, 1.72, and 4.03 percentage points over the same baseline settings. When all modules are enabled together, the accuracy reaches 97.93\%. These results show that CM$^2$ makes an independent contribution beyond the baseline transfer strategy, rather than merely relying on it. In other words, CM$^2$ and the baseline modules are complementary components: the former enhances local cross-modal interaction, while the latter provides global alignment and transfer regularization.

Having established that CM$^2$ remains effective regardless of which baseline modules are present, we further decompose its gain under the complete baseline strategy (DAL+TR+ST). Adding only CFM or only CLM raises the accuracy of N-Caltech101 from 93.45\% to 96.89\% and 95.17\% , respectively, and that of CEP-DVS from 30.50\% to 32.40\%  and 31.50\% . Combining the two modules gives the best result of 97.93\% and 32.95\%, exceeding the complete baseline by 4.48\% and 2.45\% . Both modules thus bring clear individual gains, while their combination consistently outperforms either of them, indicating that region-wise spatial interaction and reliability-aware temporal supervision are complementary rather than redundant.

\noindent\textbf{Comparison with Alternative Mixing Strategies.}
To isolate the source of CFM's performance gain, we compare our local cross-modal recombination against four controlled variants on N-Caltech101 using VGGSNN, as summarized in Table~\ref{tab:ablation_cfm_mechanism}. Replacing the masked region with semantically mismatched RGB features from another sample (unpaired RGB) causes accuracy to drop sharply to 88.62\%, well below the 93.45\% transfer baseline, ruling out the hypothesis that CFM acts merely as generic feature perturbation. Restricting patch replacement to the same modality yields 93.68\%, offering only a marginal gain over the baseline and confirming that cross-modal RGB cues are indispensable. Breaking spatial coherence via scattered pixel-level mixing or removing spatial locality via global replacement reaches 94.71\% and 94.94\%, still trailing CFM at 97.93\% by 3.22 and 2.99 percentage points, respectively. These results demonstrate that CFM improves event recognition specifically through semantically aligned, spatially coherent local cross-modal interaction rather than simple regularization.

\noindent\textbf{Comparison with Alternative Temporal Distillation Strategies.}
Table~\ref{tab:ablation_clm_mechanism} further isolates the design choices of CLM under the same CFM configuration and distillation weight. Removing correctness filtering via uniform averaging over all RGB and DVS timesteps drops accuracy from 97.93\% to 95.17\%, while replacing ground-truth gating with top-50\% softmax confidence selection yields 94.83\%, indicating that unreliable or overconfident errors still degrade teacher quality. Restricting the teacher pool to DVS timesteps alone lowers accuracy to 94.71\%, confirming the benefit of cross-modal teacher aggregation. Together, these controls verify that both cross-modal aggregation and correctness-based filtering are essential to the effectiveness of CLM.

\noindent\textbf{Sensitivity Analysis of Loss Weights.}
Table~\ref{tab:hyper_sensitivity} examines the sensitivity of the loss weights $\lambda_{\mathrm{l}}$, $\lambda_{\mathrm{a}}$, and $\lambda_{\mathrm{m}}$ on N-Caltech101 using VGGSNN. Overall, CM$^2$ achieves its best accuracy of 97.93\% under the default configuration of $\lambda_{\mathrm{l}}=0.24$, $\lambda_{\mathrm{a}}=0.5$, and $\lambda_{\mathrm{m}}=1.0$, while maintaining consistently strong performance across all tested settings. Both the CLM weight $\lambda_{\mathrm{l}}$ and the domain alignment weight $\lambda_{\mathrm{a}}$ exhibit only minor fluctuations around their optima, indicating low sensitivity to exact parameter tuning. For the feature mixture weight $\lambda_{\mathrm{m}}$, a moderate value achieves the best balance between mixed-branch supervision and target DVS learning, whereas overly large values gradually lower accuracy as the auxiliary mixed objective over-dominates training. Across the entire tested range, CM$^2$ remains well above the transfer baseline, confirming that its effectiveness does not rely on brittle hyperparameter choices.

\begin{table}[t]
\centering
\caption{Sensitivity analysis of loss weights ($\lambda_{\mathrm{l}}$, $\lambda_{\mathrm{a}}$, and $\lambda_{\mathrm{m}}$) on N-Caltech101 using VGGSNN. Best results are highlighted in \textbf{bold}.}
\label{tab:hyper_sensitivity}
\small
\renewcommand{\arraystretch}{1.02}
\setlength{\tabcolsep}{7pt}
\begin{tabular}{clccccc}
\toprule
Param. & Metric & \multicolumn{5}{c}{Tested Settings} \\
\midrule
\multirow{2}{*}{$\lambda_{\mathrm{l}}$}
& Value     & 0.20  & 0.22  & \textbf{0.24}  & 0.26  & 0.28  \\
& Acc. (\%) & 97.36 & 97.24 & \textbf{97.93} & 97.70 & 97.59 \\
\cmidrule(lr){1-7}
\multirow{2}{*}{$\lambda_{\mathrm{a}}$}
& Value     & 0.2   & \textbf{0.5}   & 1.0   & 2.0   & 3.0   \\
& Acc. (\%) & 97.36 & \textbf{97.93} & 97.47 & 97.47 & 97.36 \\
\cmidrule(lr){1-7}
\multirow{2}{*}{$\lambda_{\mathrm{m}}$}
& Value     & 0.0   & \textbf{1.0}   & 2.0   & 3.0   & 4.0   \\
& Acc. (\%) & 97.47 & \textbf{97.93} & 97.36 & 96.78 & 96.67 \\
\bottomrule
\end{tabular}
\end{table}

\begin{figure*}[!t]
    \centering

    \begin{minipage}[t]{0.31\textwidth}
        \centering
        \includegraphics[height=4.2cm]{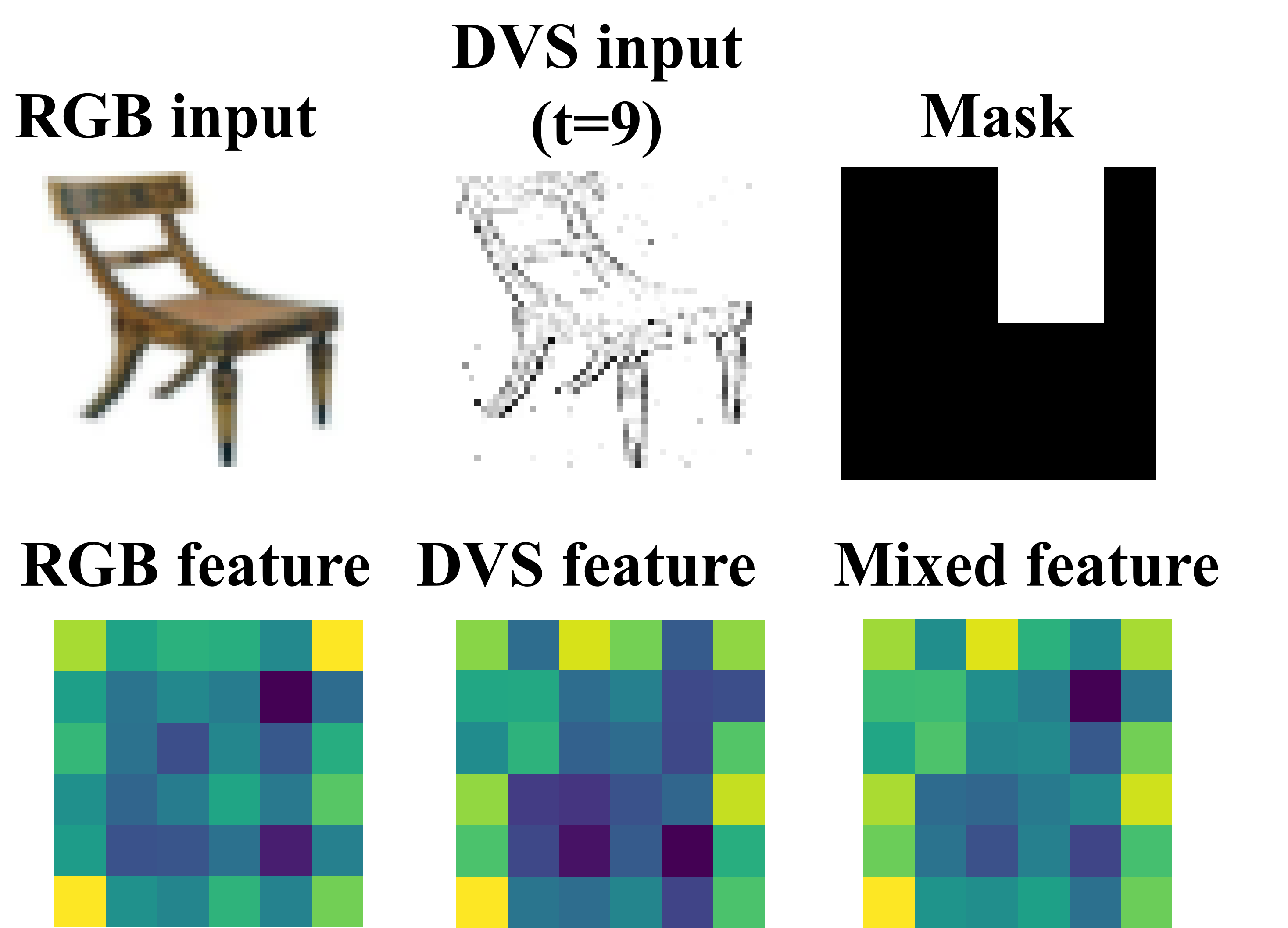}\\
        \small (a) Chair ($t=9$)
    \end{minipage}
    \hfill
    \begin{minipage}[t]{0.31\textwidth}
        \centering
        \includegraphics[height=4.2cm]{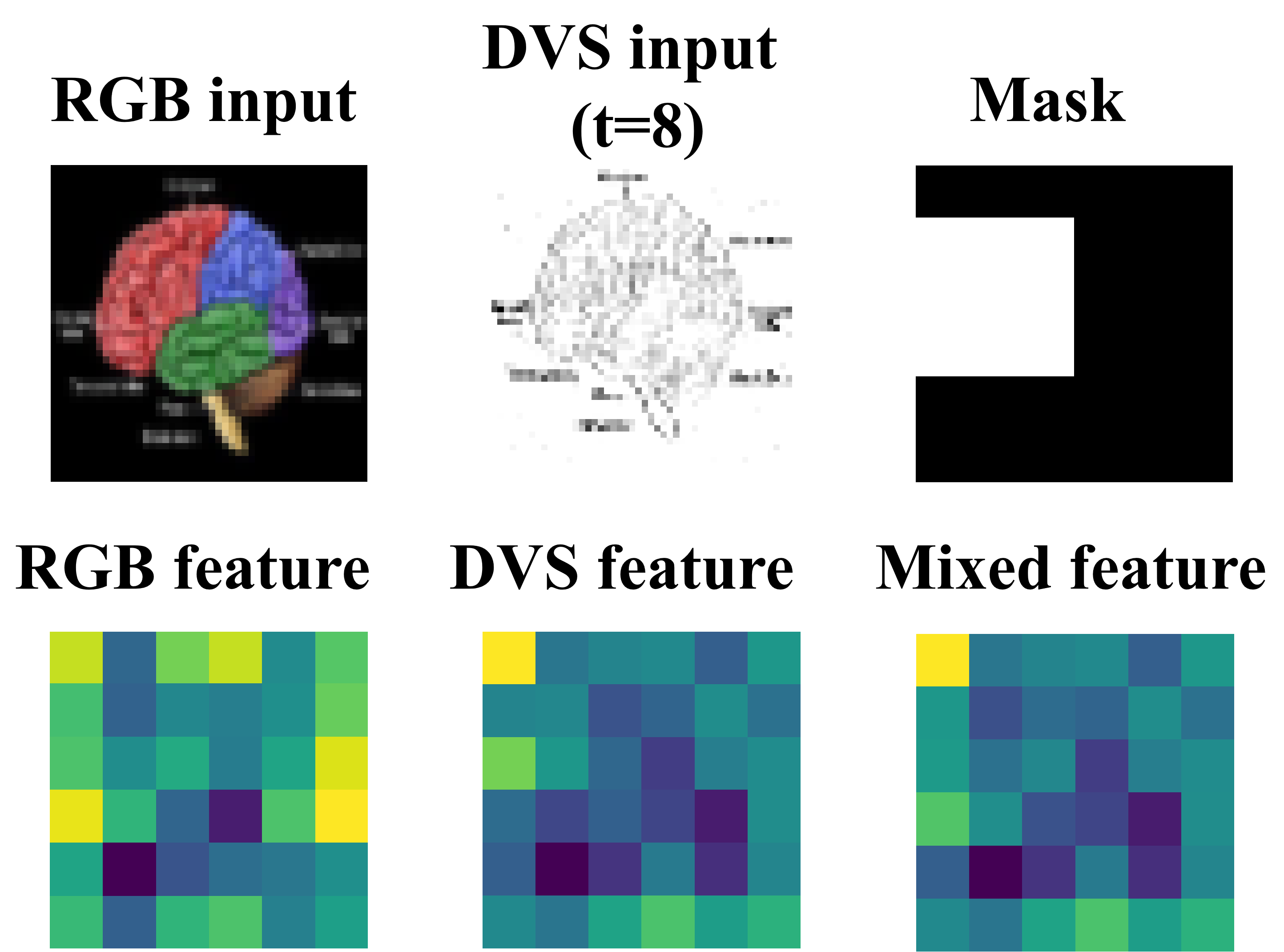}\\
        \small (b) Brain ($t=8$)
    \end{minipage}
    \hfill
    \begin{minipage}[t]{0.31\textwidth}
        \centering
        \includegraphics[height=4.2cm]{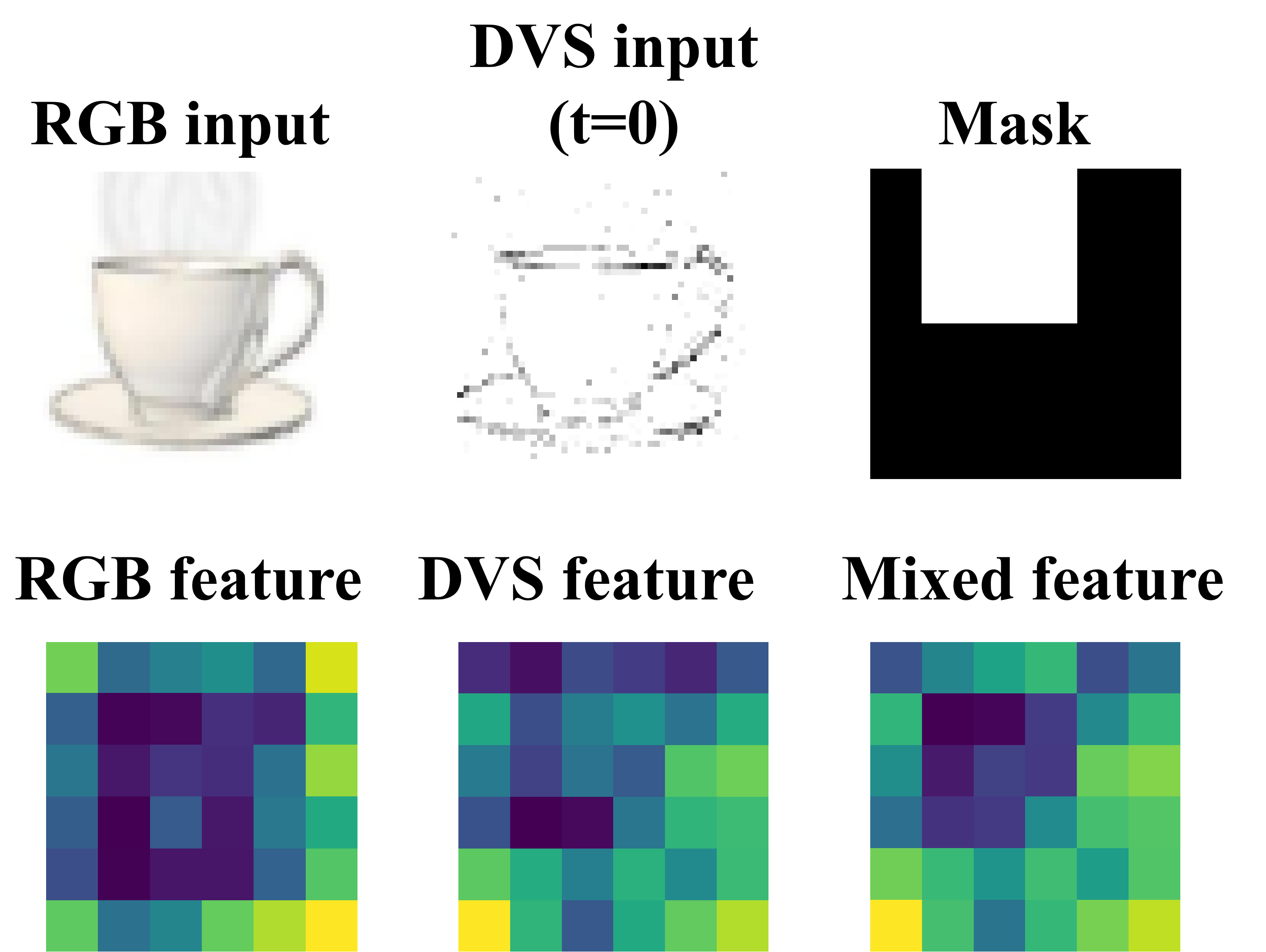}\\
        \small (c) Cup ($t=0$)
    \end{minipage}

    \caption{
    Feature-level spatial mixing on N-Caltech101. Rows show the inputs and masks, and the corresponding RGB, DVS, and mixed features.}
    \label{fig:feature_mix}
\end{figure*}

\begin{figure}[!t]
    \centering
    \begin{minipage}[t]{0.48\linewidth}
        \centering
        \includegraphics[width=\linewidth]{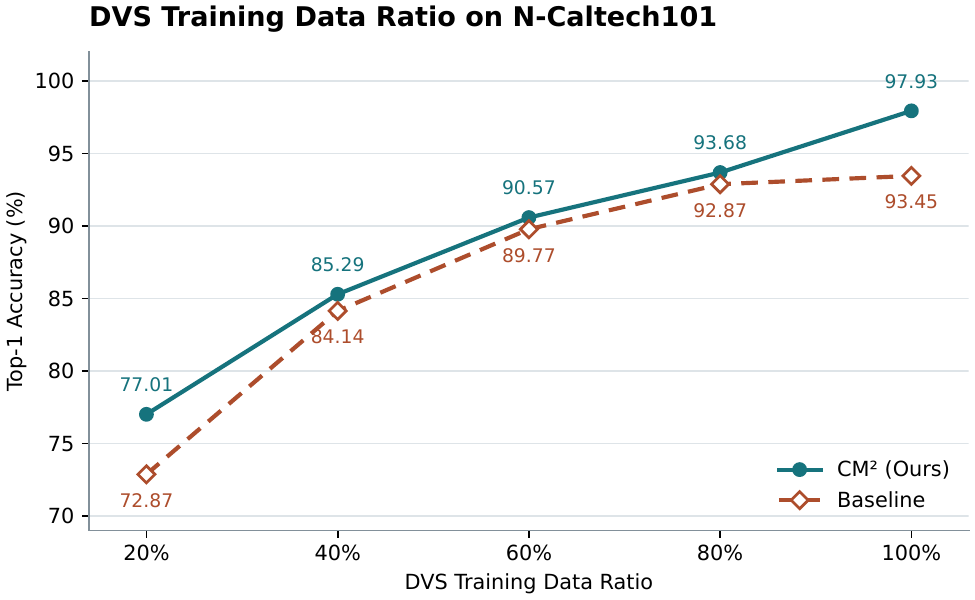}\par
        \small (a) DVS training data ratio
    \end{minipage}
    \hfill
    \begin{minipage}[t]{0.48\linewidth}
        \centering
        \includegraphics[width=\linewidth]{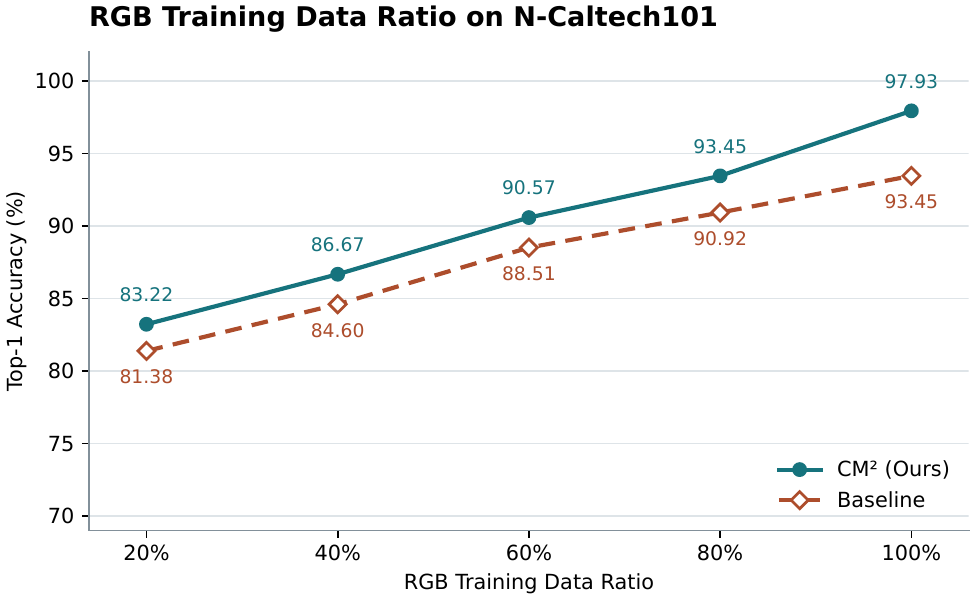}\par
        \small (b) RGB training data ratio
    \end{minipage}
    \caption{Top-1 accuracy of CM$^2$ and the baseline on N-Caltech101
    under different DVS and RGB training data ratios.}
    \label{fig:training_data_ratio}
\end{figure}

\subsection{Analysis and Discussion}

\noindent\textbf{Performance under Limited Training Data.}
To evaluate the data efficiency of CM$^2$, we conduct two experiments on N-Caltech101 using VGGSNN. We vary the proportion of either target DVS training data or source RGB training data from 20\% to 100\% in steps of 20 percentage points, while keeping the other modality at 100\%.

As shown in Fig.~\ref{fig:training_data_ratio}(a), CM$^2$ consistently outperforms the baseline across all target DVS ratios, achieving 77.01\% versus 72.87\% at 20\% for a 4.14-percentage-point gain and 93.68\% at 80\%, already surpassing the full-data baseline of 93.45\%. Similarly, Fig.~\ref{fig:training_data_ratio}(b) shows that the advantage persists as source RGB data are reduced, with gains ranging from 1.84 to 4.48 percentage points across all five ratios: CM$^2$ reaches 83.22\% at 20\% RGB data, matches the full-data baseline of 93.45\% at 80\%, and attains 97.93\% versus 93.45\% under the full-data setting. Together, these results confirm that CM$^2$ consistently improves event recognition when either modality is limited, especially under scarce target DVS data.

\begin{figure}[!t]
    \centering

    \begin{minipage}[t]{0.485\linewidth}
        \centering
        \includegraphics[width=\linewidth]{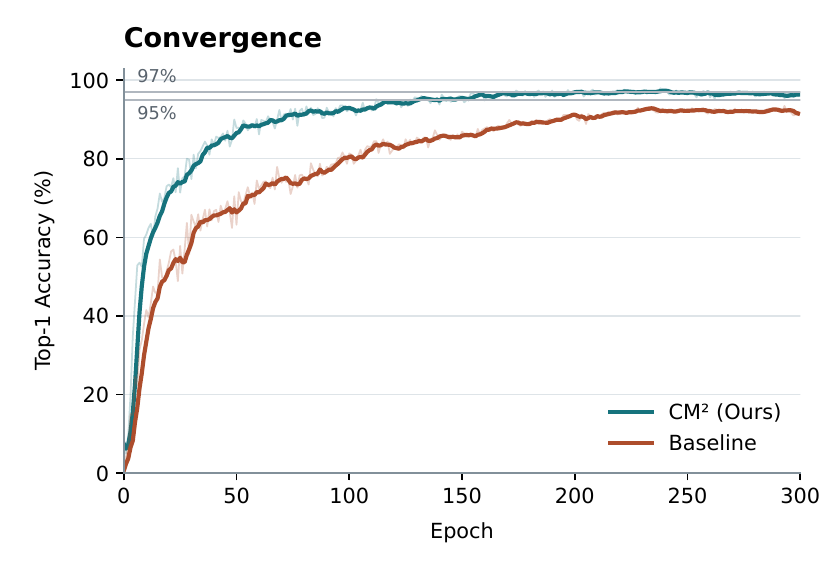}\par
        \vspace{2pt}
        \footnotesize (a) Convergence
    \end{minipage}
    \hfill
    \begin{minipage}[t]{0.485\linewidth}
        \centering
        \includegraphics[width=\linewidth]{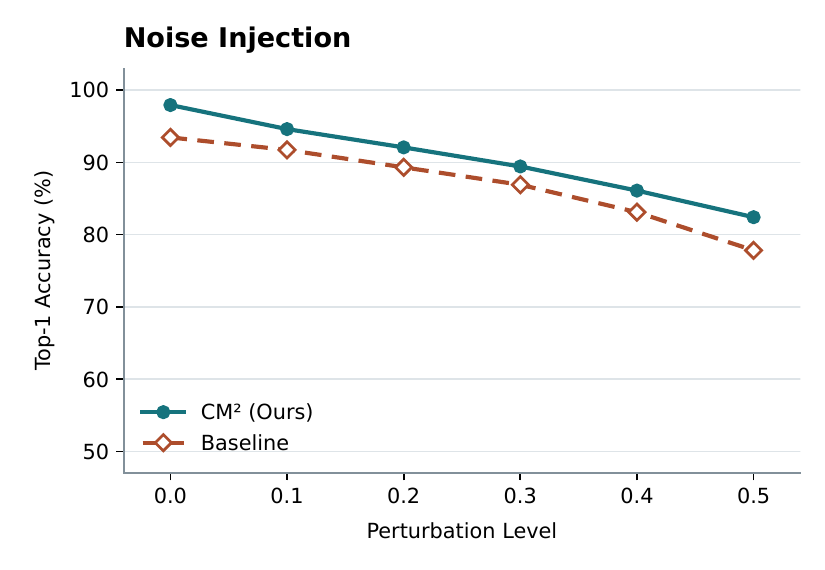}\par
        \vspace{2pt}
        \footnotesize (b) Noise injection
    \end{minipage}

    \par\vspace{0.6em}

    \begin{minipage}[t]{0.485\linewidth}
        \centering
        \includegraphics[width=\linewidth]{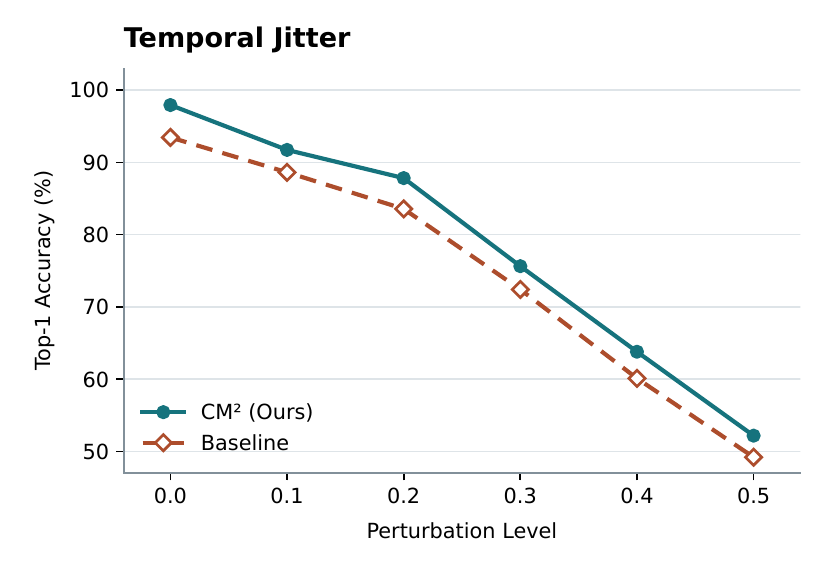}\par
        \vspace{2pt}
        \footnotesize (c) Temporal jitter
    \end{minipage}
    \hfill
    \begin{minipage}[t]{0.485\linewidth}
        \centering
        \includegraphics[width=\linewidth]{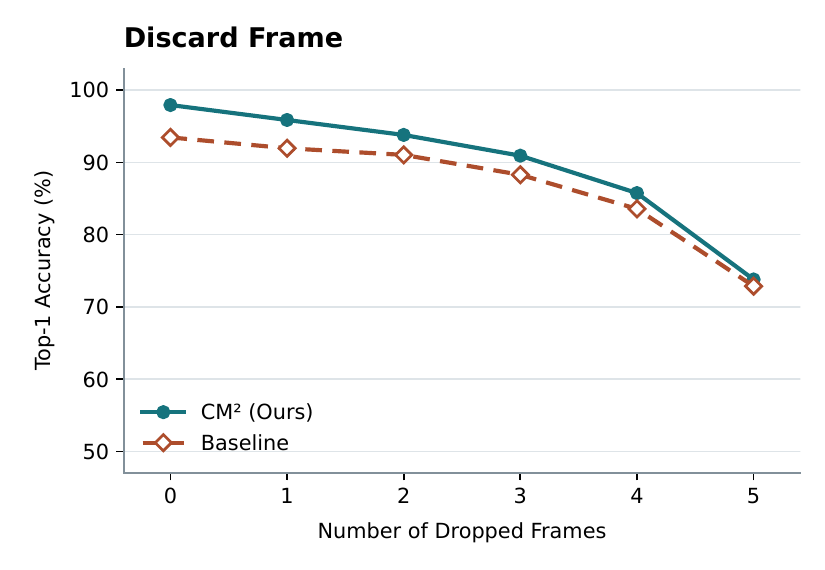}\par
        \vspace{2pt}
        \footnotesize (d) Frame dropping
    \end{minipage}

    \caption{Convergence and perturbation robustness comparison between CM$^2$ and the baseline on N-Caltech101. (a) Validation Top-1 accuracy across training epochs. (b)--(d) Top-1 accuracy under noise injection, temporal jitter, and frame dropping, where a perturbation level of zero denotes unperturbed inputs.}
    \label{fig:conv_robustness}
\end{figure}

\noindent\textbf{Convergence Analysis.}
We compare the convergence behavior of CM$^2$ and the baseline on N-Caltech101 using VGGSNN in Fig.~\ref{fig:conv_robustness}(a). Throughout the 300-epoch training process, CM$^2$ exhibits a noticeably steeper accuracy rise in the early stage, rapidly reaching a high performance level, whereas the baseline improves more slowly and requires substantially more epochs to approach its plateau. Moreover, CM$^2$ surpasses the 95\% reference line well before mid-training and continues to climb smoothly above 97\% toward a peak accuracy of 97.93\%, while the baseline gradually saturates below 95\% at a lower peak of 93.45\%. Across the late training stage, CM$^2$ also maintains a consistently higher and steadier validation trajectory with smaller oscillations. These results demonstrate that combining fine-grained cross-modal feature mixture with reliability-aware temporal supervision provides more effective supervisory signals for SNN optimization, leading to faster and more stable convergence as well as stronger final discriminability in the event domain.

\noindent\textbf{Robustness under Event Perturbations.}
We further evaluate the test-time robustness of CM$^2$ and the baseline on N-Caltech101 under three representative event-frame perturbations-noise injection, temporal jitter, and frame dropping-as shown in Fig.~\ref{fig:conv_robustness}(b)--(d). Although increasing perturbation severity degrades both models, CM$^2$ consistently achieves higher recognition accuracy across all evaluated perturbation types and severity levels. Under noise injection, CM$^2$ maintains a clear performance advantage throughout, retaining 82.41\% accuracy at the highest noise level compared with 77.82\% for the baseline. Under temporal jitter, CM$^2$ remains consistently superior across different jitter strengths, achieving 52.18\% accuracy at the strongest perturbation level, compared with 49.20\% for the baseline. Similarly, under random frame dropping, CM$^2$ maintains its performance advantage even when half of the event frames are removed, reaching 73.79\% versus 72.87\% for the baseline. Although the performance margin narrows under severe temporal perturbations, these results demonstrate that the recognition gains achieved by CM$^2$ persist across diverse event perturbations, highlighting the effectiveness of cross-modal knowledge transfer under noisy and temporally incomplete event inputs.

\begin{figure}[!t]
    \centering

    \begin{minipage}[t]{0.485\linewidth}
        \centering
        \includegraphics[width=\linewidth]{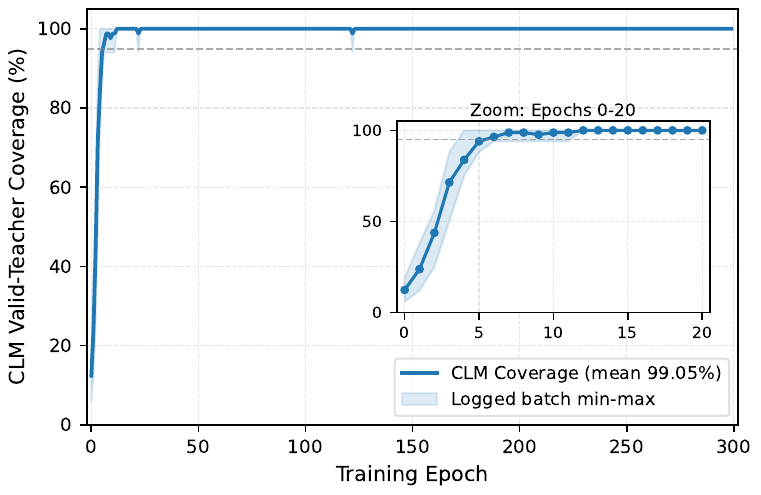}\par
        \vspace{2pt}
        \footnotesize (a) CLM teacher coverage
    \end{minipage}
    \hfill
    \begin{minipage}[t]{0.485\linewidth}
        \centering
        \includegraphics[width=\linewidth]{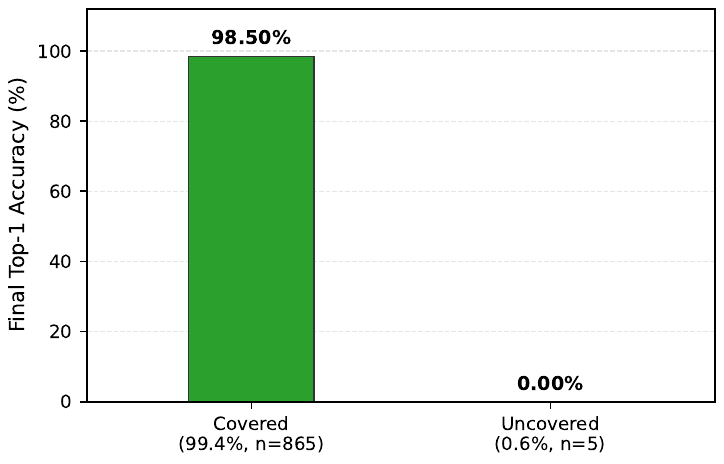}\par
        \vspace{2pt}
        \footnotesize (b) Coverage accuracy split
    \end{minipage}

    \par\vspace{0.6em}

    \begin{minipage}[t]{0.485\linewidth}
        \centering
        \includegraphics[width=\linewidth]{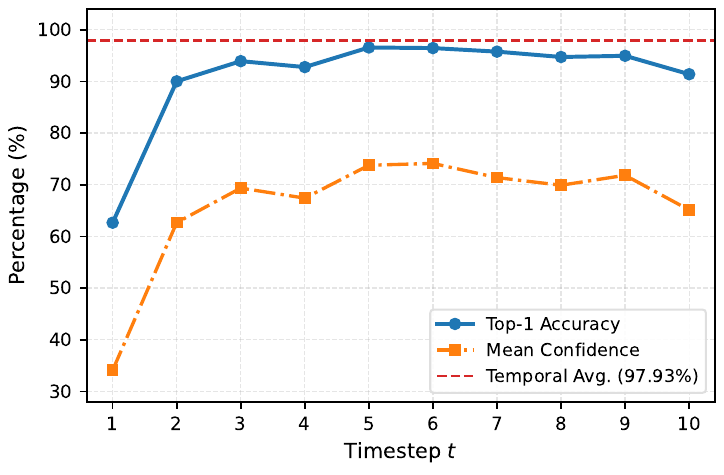}\par
        \vspace{2pt}
        \footnotesize (c) Per-timestep reliability
    \end{minipage}
    \hfill
    \begin{minipage}[t]{0.485\linewidth}
        \centering
        \includegraphics[width=\linewidth]{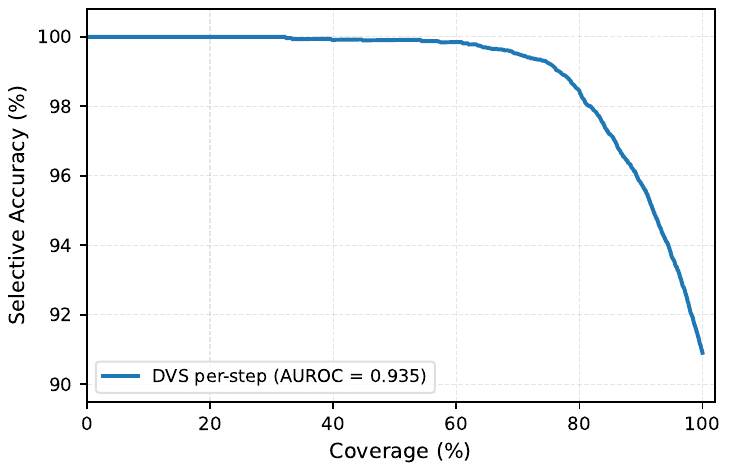}\par
        \vspace{2pt}
        \footnotesize (d) Selective prediction
    \end{minipage}

    \caption{Analysis of CLM supervision coverage and per-timestep reliability on N-Caltech101 using VGGSNN ($T=10$). (a) Valid-teacher coverage across training epochs with an early-stage zoom-in (epochs 0--20). (b) Final Top-1 accuracy of test samples with and without at least one correct DVS timestep. (c) Per-timestep Top-1 accuracy and mean confidence of the deployed DVS branch. (d) Selective prediction curve of per-timestep DVS outputs.}
    \label{fig:clm_reliability_analysis}
\end{figure}

\noindent\textbf{CLM Coverage and Per-Timestep Reliability.}
Fig.~\ref{fig:clm_reliability_analysis} analyzes the supervision coverage of CLM and the per-timestep reliability of the deployed DVS branch on N-Caltech101. As shown in Fig.~\ref{fig:clm_reliability_analysis}(a), valid-teacher coverage starts low at initialization to avoid misleading early predictions, rises rapidly past 95\% within the first few epochs, and remains near 100\% throughout almost the entire training process, averaging 99.05\% overall. To examine whether excluded instances correspond to harder examples, Fig.~\ref{fig:clm_reliability_analysis}(b) groups test samples by whether at least one DVS timestep predicts correctly. Over 99.4\% of test samples are covered and achieve high accuracy, whereas the uncovered subset accounts for less than 0.6\% of the data and remains misclassified. This confirms that excluded samples are indeed harder cases, but they form a negligible fraction after early warmup and continue to receive standard classification supervision rather than being persistently ignored.

Fig.~\ref{fig:clm_reliability_analysis}(c) directly supports the temporal motivation behind CLM. Individual DVS timesteps exhibit pronounced reliability disparities: early spiking outputs are considerably less accurate due to limited temporal accumulation, middle timesteps reach peak accuracy, and the final steps slightly decline, while temporal aggregation consistently surpasses every individual timestep to reach 97.93\%. Although raw softmax confidence stays moderately conservative under label smoothing and TET regularization, its trajectory closely mirrors per-timestep accuracy. Consistently, the selective prediction curve in Fig.~\ref{fig:clm_reliability_analysis}(d) attains an AUROC of 0.935 and maintains high accuracy across wide coverage levels, confirming that timestep-wise reliability varies substantially and benefits from selective temporal supervision.

\noindent\textbf{Deployment Efficiency.}
CM$^2$ introduces additional computation mainly during training. As shown in Table~\ref{tab:efficiency}, the RGB stream, CFM, CLM, mixed classifier, and ratio head are removed after training, so the deployed model uses the same DVS-only path as the baseline. The inference setting of CM$^2$ keeps the same parameter count and dense MACs as the baseline while slightly reducing SynOps. Table~\ref{tab:deploy_latency} further confirms that under DVS-only deployment, CM$^2$ achieves comparable latency and throughput while delivering the accuracy gains reported in Table~\ref{tab:comparison_main}. This confirms that the proposed modules incur overhead only at training time without compromising DVS-only deployment.

\begin{figure}[!t]
    \centering

    \begin{minipage}[t]{0.48\linewidth}
        \centering
        \includegraphics[width=\linewidth,height=3.0cm]{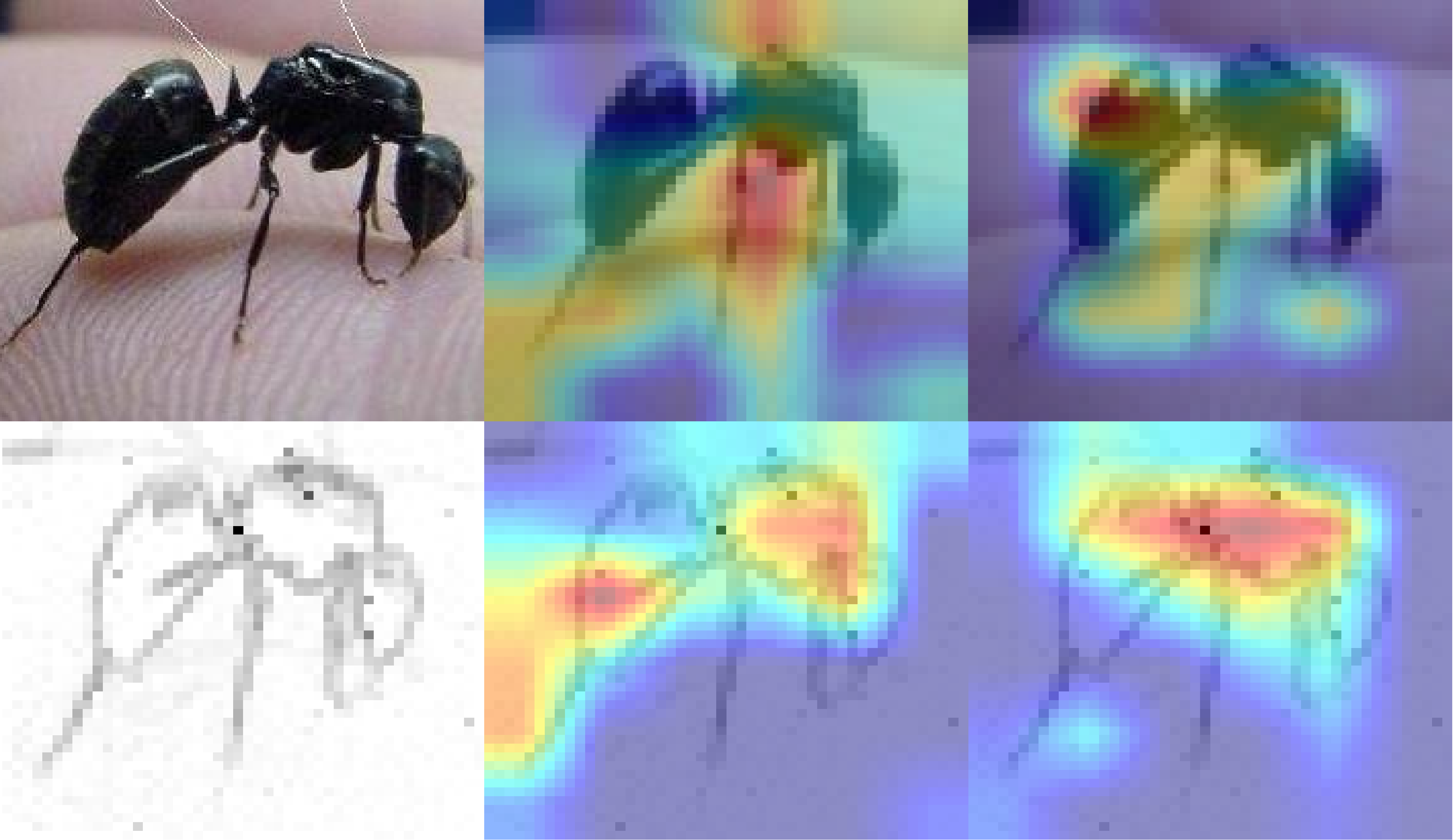}\\
        \small (a) Ant
    \end{minipage}
    \hfill
    \begin{minipage}[t]{0.48\linewidth}
        \centering
        \includegraphics[width=\linewidth,height=3.0cm]{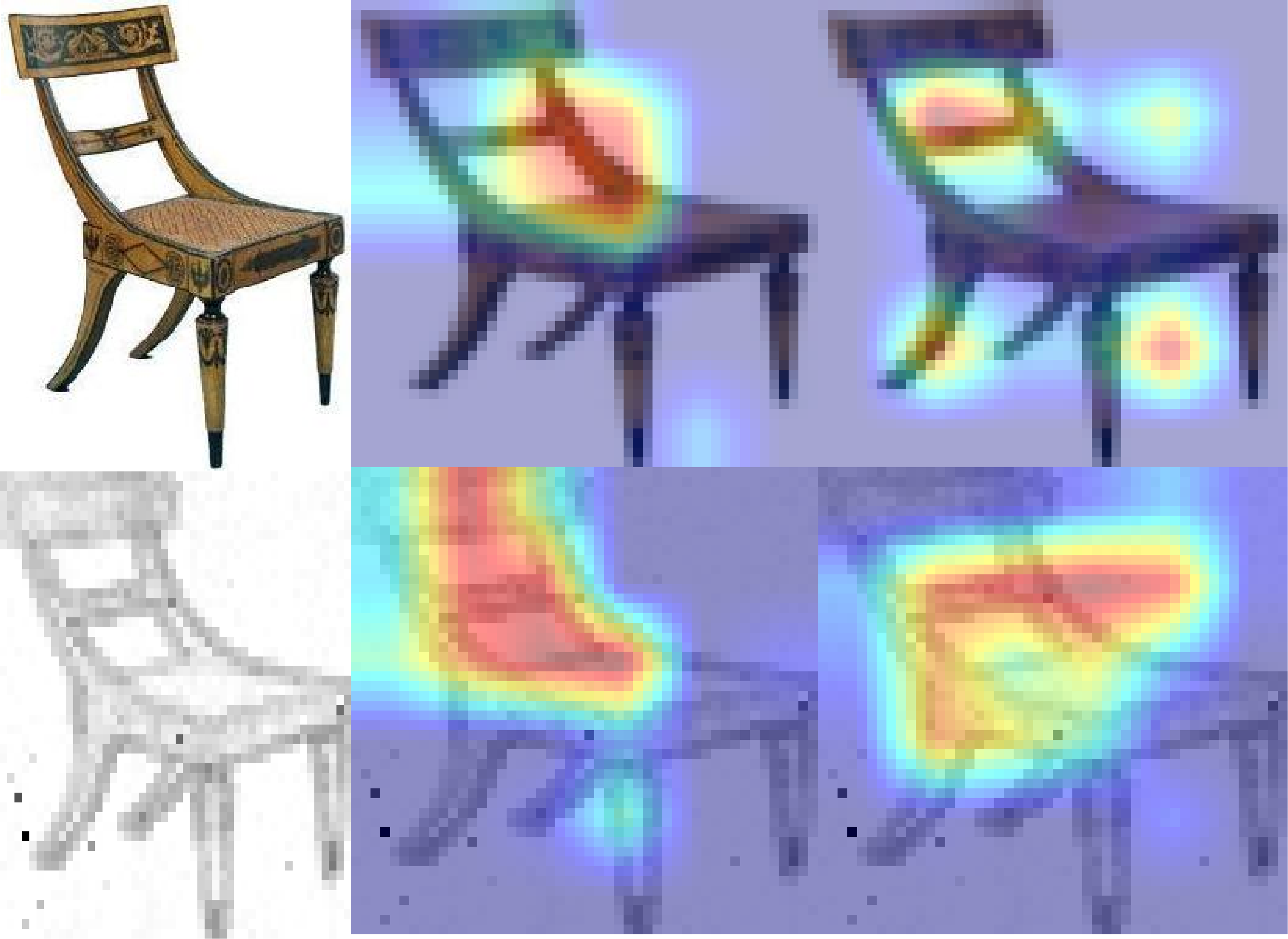}\\
        \small (b) Chair
    \end{minipage}

    \vspace{0.5em}

    \begin{minipage}[t]{0.48\linewidth}
        \centering
        \includegraphics[width=\linewidth,height=3.0cm]{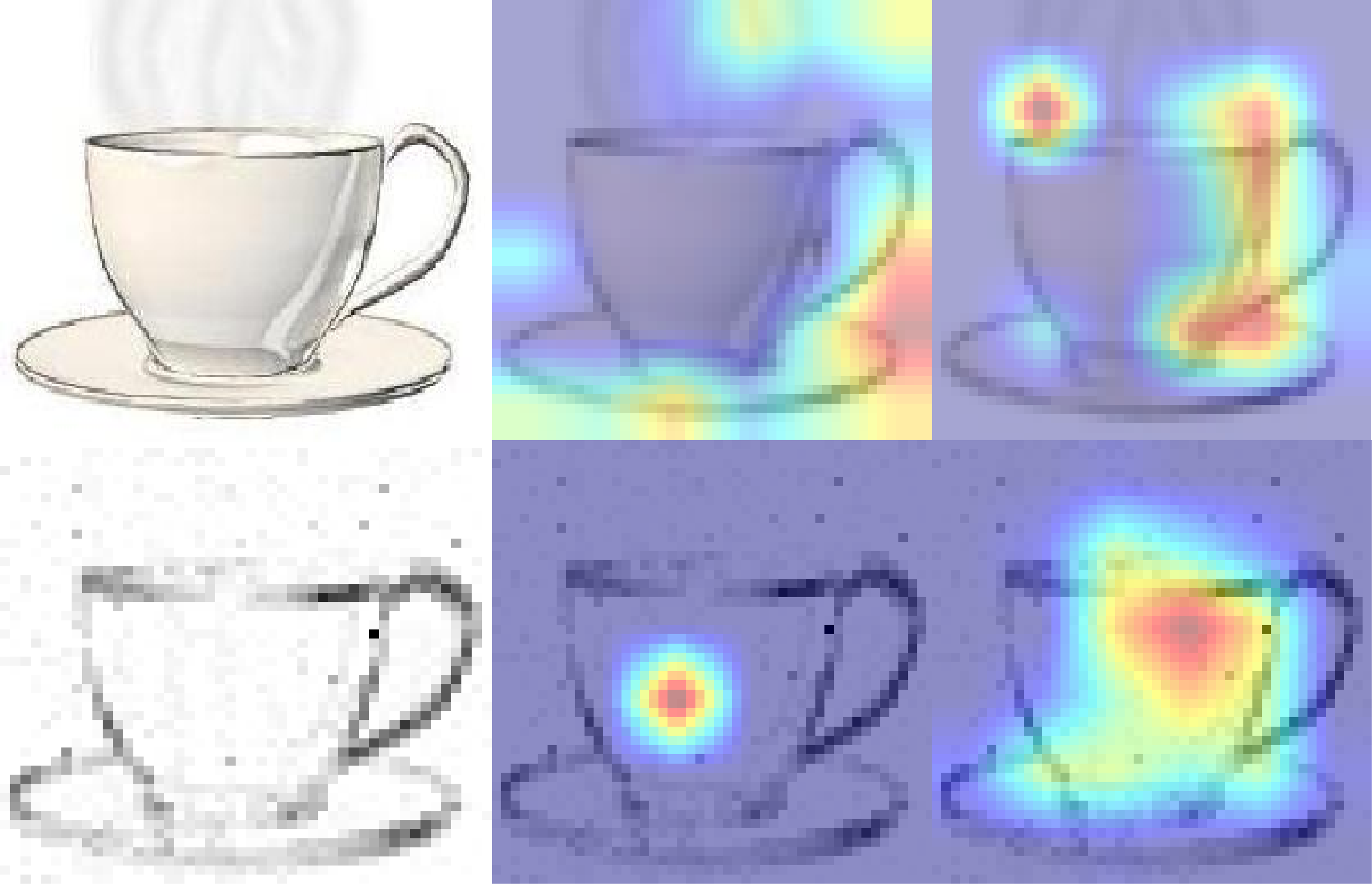}\\
        \small (c) Cup
    \end{minipage}
    \hfill
    \begin{minipage}[t]{0.48\linewidth}
        \centering
        \includegraphics[width=\linewidth,height=3.0cm]{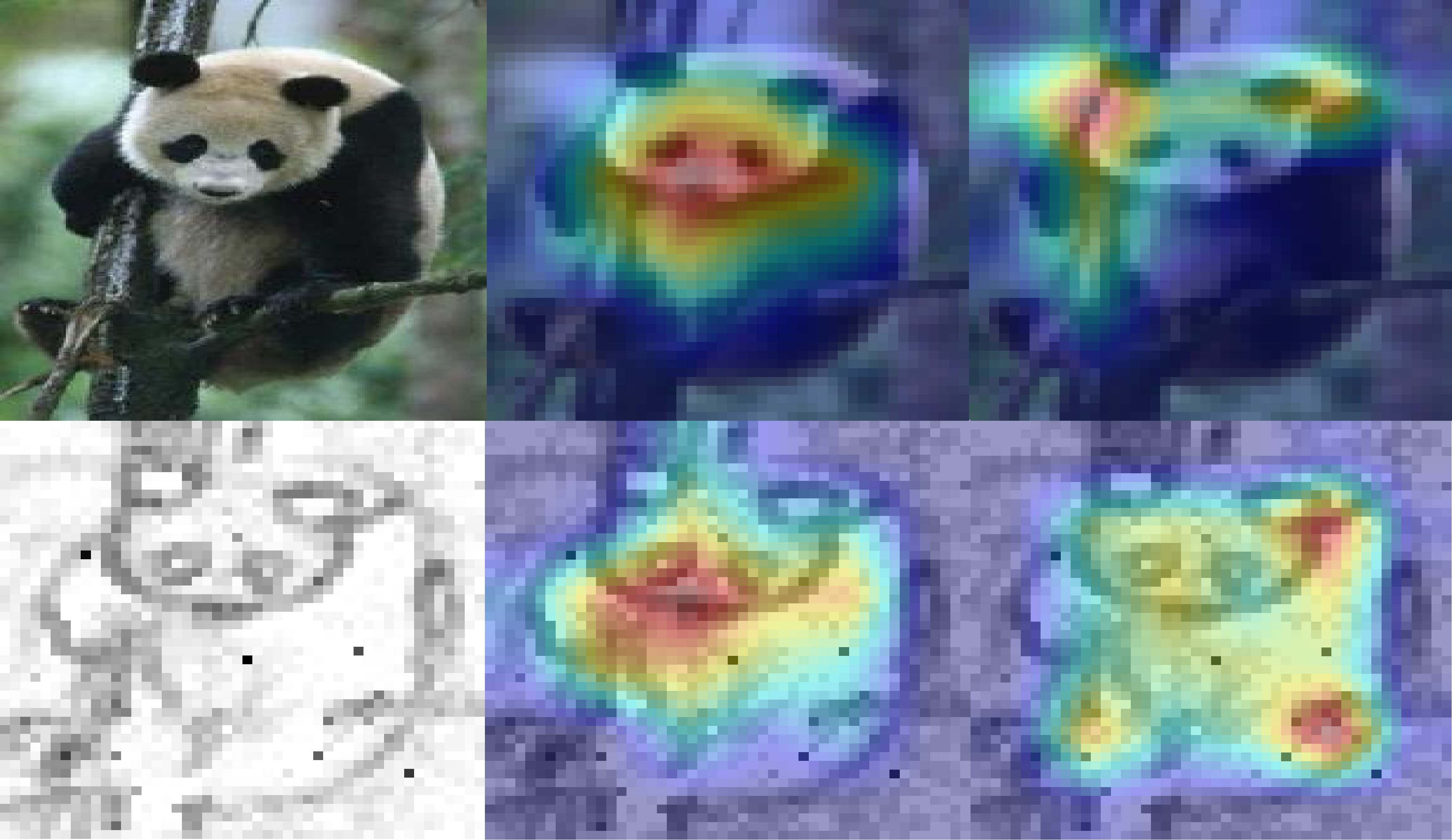}\\
        \small (d) Panda
    \end{minipage}

    \caption{
    Class activation maps on Caltech101 and N-Caltech101. Rows show static images and event-frame representations. Columns show the input, baseline, and our method.}
    \label{fig:cam}
\end{figure}

\noindent\textbf{Visual Explanations from Deep Networks.}
To further analyze how the proposed method improves cross-modal feature learning, we employ Grad-CAM++ \cite{chattopadhyay2017grad} to visualize the discriminative regions that contribute most to the final classification decision. As shown in Fig.~\ref{fig:cam}, we compare the class activation maps of the baseline and our method on both static images from Caltech101 and frame representations constructed from N-Caltech101 event streams.

Compared with the baseline, our method produces more concentrated and semantically meaningful responses on the target objects across categories. In the \emph{ant}, \emph{chair},\emph{cup} and  \emph{Panda} examples, the baseline often shows scattered attention or background distraction, especially for event-frame inputs, whereas our method focuses more consistently on object contours and discriminative local structures. The highlighted regions are also more consistent across static and event inputs of the same category, indicating more effective transfer of complementary RGB knowledge to the event domain. These observations suggest that CFM helps the network learn more robust and category-relevant representations for event-based recognition.

\begin{table}[t]
\centering
\caption{Computation profiling under the same N-Caltech101 setting.}
\label{tab:efficiency}
\small
\renewcommand{\arraystretch}{0.9}
\setlength{\tabcolsep}{2.5pt}
\begin{tabular}{lcccc}
\toprule
Setting & Path & Params & MACs & SynOps \\
\midrule
Training (Baseline) & RGB+DVS & 10.17M & 136.21G & 22.84G \\
Training (Ours) & RGB+DVS+Mix & 10.62M & 144.72G & 23.47G \\
Inference (Baseline) & DVS & 9.68M & 68.10G & 11.42G \\
Inference (Ours) & DVS & 9.68M & 68.10G & 10.99G \\
\bottomrule
\end{tabular}
\end{table}

\begin{figure}[t]
    \centering

    \begin{minipage}[b]{0.46\linewidth}
        \centering
        \includegraphics[width=\linewidth]{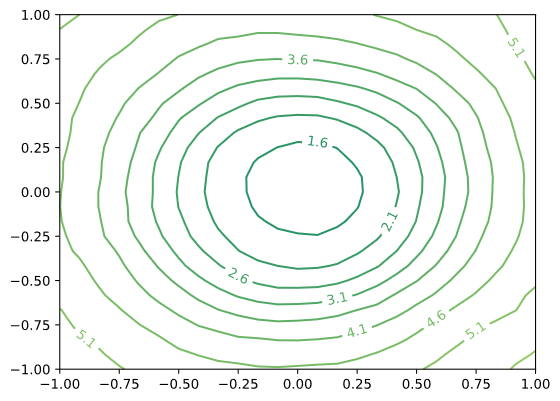}\\
        \small (a) Baseline (N-Caltech101)
        \label{fig:loss_baseline_ncal}
    \end{minipage}
    \hfill
    \begin{minipage}[b]{0.46\linewidth}
        \centering
        \includegraphics[width=\linewidth]{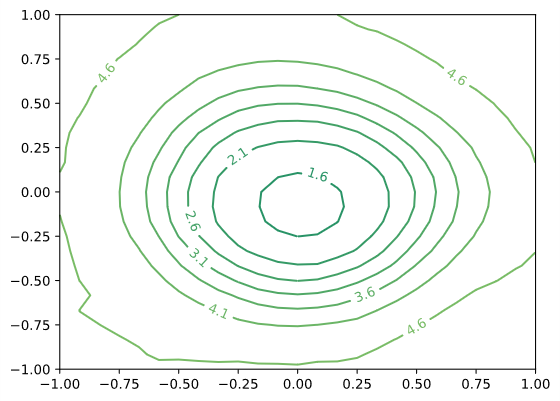}\\
        \small (b) Ours (N-Caltech101)
        \label{fig:loss_ours_ncal}
    \end{minipage}

    \vspace{1em}

    \begin{minipage}[b]{0.46\linewidth}
        \centering
        \includegraphics[width=\linewidth]{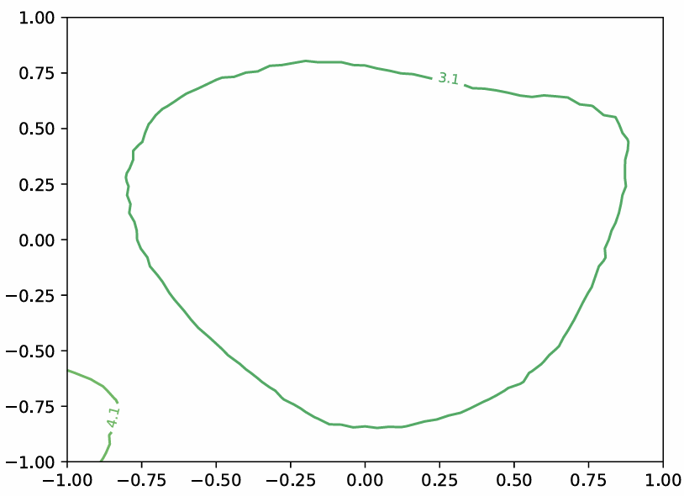}\\
        \small (c) Baseline (CEP-DVS)
        \label{fig:loss_baseline_cep}
    \end{minipage}
    \hfill
    \begin{minipage}[b]{0.46\linewidth}
        \centering
        \includegraphics[width=\linewidth]{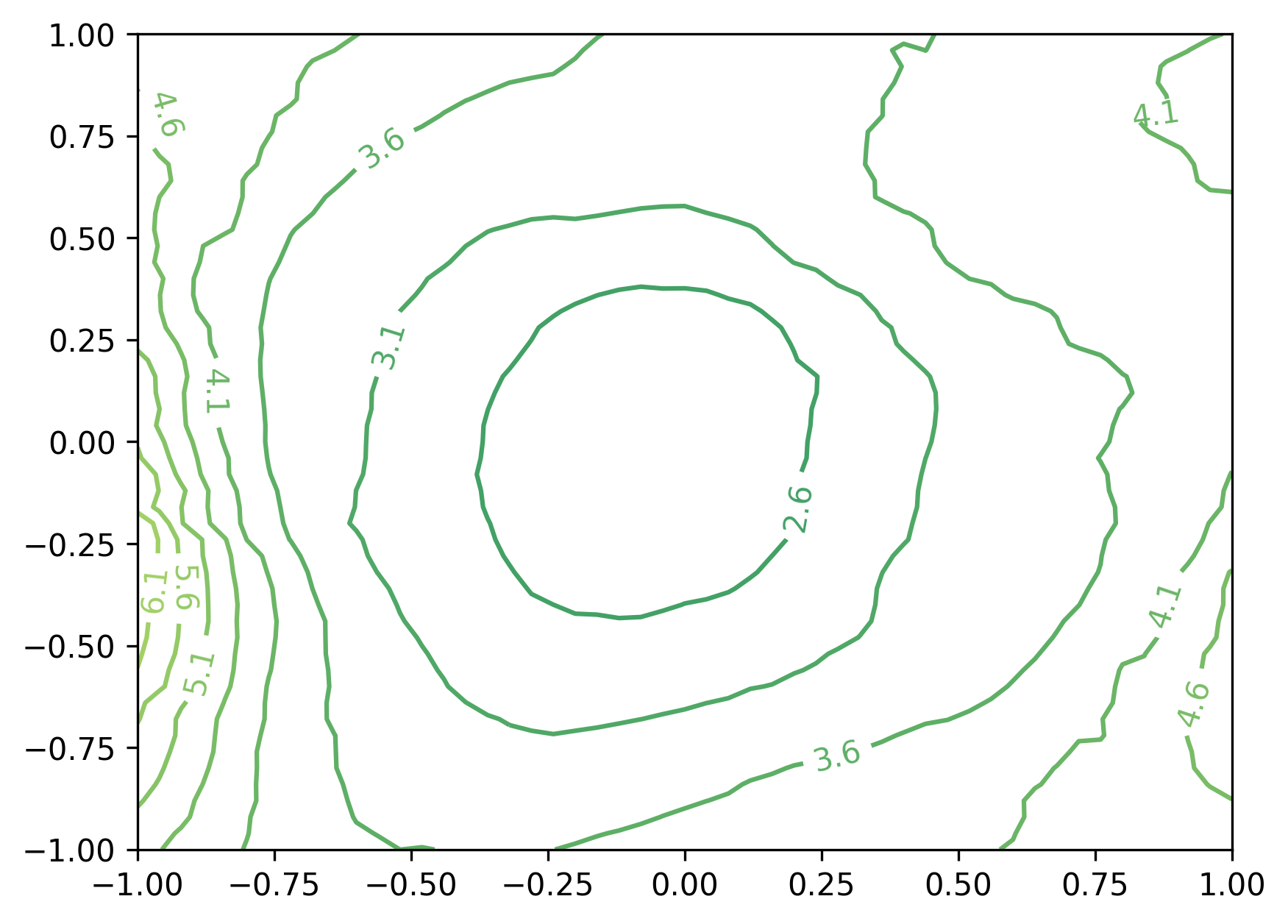}\\
        \small (d) Ours (CEP-DVS)
        \label{fig:loss_ours_cep}
    \end{minipage}

    \caption{Visualization of the loss landscapes for the baseline and our method on different datasets.}
    \label{fig:loss_landscape}
\end{figure}

\noindent\textbf{Loss Landscape Analysis.}
To further analyze the optimization characteristics of the proposed method, we compare the 2D loss landscapes of the baseline and our method on N-Caltech101 and CEP-DVS using the visualization strategy in \cite{visualloss}. As illustrated in Fig.~\ref{fig:loss_landscape}, our method exhibits better-conditioned optimization landscapes on both datasets. On N-Caltech101, our method yields smooth and regular contours with a wider outer basin and milder overall loss growth across the perturbation region than the baseline, which is associated with stronger generalization stability. On the more challenging CEP-DVS dataset, the baseline remains in a high-loss, poorly structured region due to the larger modality gap, whereas our method converges to a distinctly lower-loss and more coherent basin around the minimum. Together, these observations suggest that CFM and CLM provide more effective training supervision, facilitating both smoother generalization geometry and deeper optimization in the event domain.

\begin{table}[t]
\centering
\caption{Deployment efficiency under batch size 1 and $T=10$ on N-Caltech101.}
\label{tab:deploy_latency}
\small
\renewcommand{\arraystretch}{1.02}
\setlength{\tabcolsep}{0pt}
\begin{tabular*}{\columnwidth}{@{\extracolsep{\fill}}lcccc}
\toprule
Method & Path & Params & Latency & Throughput \\
\midrule
Baseline      & DVS only & 9.68M & 20.19 ms          & 49.54 samples/s \\
CM$^2$ (Ours) & DVS only & 9.68M & \textbf{19.84 ms} & \textbf{50.39 samples/s} \\
\bottomrule
\end{tabular*}
\end{table}

\noindent\textbf{Feature-Level Spatial Mixing Visualization.}
To provide a more intuitive understanding of the proposed spatial mixing mechanism, Fig.~\ref{fig:feature_mix} presents representative feature-level visualization results at selected timesteps. For each sample, we show the RGB input, the corresponding DVS frame, the spatial mixing mask, the RGB feature map, the DVS feature map, and the mixed feature map after spatial mixing. The results show that the stochastic spatial mask enables spatially selective cross-modal fusion rather than uniform feature blending. Specifically, the mixed feature map preserves category-relevant structural responses while incorporating complementary cues from both RGB and DVS features, demonstrating the effectiveness of the proposed module in enhancing cross-modal interaction.

\section{Conclusion}

In this paper, we propose a CM$^2$ framework for RGB-to-event knowledge transfer in SNN recognition. CFM enables fine-grained feature transfer, while CLM leverages reliable timestep-wise predictions to improve temporal consistency. Together, they facilitate effective knowledge transfer from RGB models to event-based SNNs. Experiments on multiple RGB-to-event benchmarks demonstrate the effectiveness of our method over existing approaches.

\bibliographystyle{IEEEtran}
\bibliography{ref}   

\end{document}